\pdfoutput=1
\documentclass[letterpaper]{article} % DO NOT CHANGE THIS
\usepackage[preprint]{aaai2027}
\usepackage[hyphens]{url} % DO NOT CHANGE THIS
\usepackage{graphicx} % DO NOT CHANGE THIS
\usepackage{natbib} % DO NOT CHANGE THIS AND DO NOT ADD OPTIONS
\usepackage{caption} % DO NOT CHANGE THIS AND DO NOT ADD OPTIONS
\usepackage{amsmath}
\usepackage{amssymb}
\usepackage{booktabs}
\usepackage{multirow}
\usepackage{algorithm}
\usepackage{algpseudocode}

\newcommand{\pp}{\,pp}

\newenvironment{supplementtable}
  {\par\medskip\noindent\begin{minipage}{\columnwidth}\captionsetup{type=table}\centering}
  {\end{minipage}\par\medskip}

\newenvironment{supplementfigure}
  {\par\medskip\noindent\begin{minipage}{\linewidth}\captionsetup{type=figure}\centering}
  {\end{minipage}\par\medskip}

\title{Visual Vital Neurons: A Sparse Neuron Set Maintains Visual Viability in Large Vision-Language Models}

\author{
    Si Chen\textsuperscript{\rm 1},
    Jie Zhao\textsuperscript{\rm 2}\corresponding,
    Jiahe Fan\textsuperscript{\rm 1},
    Qirui Chen\textsuperscript{\rm 1},\\
    Ziyuan Fang\textsuperscript{\rm 1},
    Feng Tang\textsuperscript{\rm 1},
    Xin Liu\textsuperscript{\rm 1},
    Tianzhu Zhang\textsuperscript{\rm 1}\corresponding
}
\affiliations{
    \textsuperscript{\rm 1}National Key Laboratory of Deep Space Exploration/School of Information Science and Technology, University of Science and Technology of China\\
    \textsuperscript{\rm 2}School of Computer and Information, Hefei University of Technology\\
    cs\_fisha@mail.ustc.edu.cn
}

\begin{document}

\maketitle

\begin{abstract}
Large vision-language models (LVLMs) require image evidence to remain available to downstream language generation, a property we call \emph{visual viability}. Using a few probe images and neuron-level causal interventions, we identify \emph{Visual Vital Neurons} (VVNs), an extremely sparse and cross-task-consistent set of vision-encoder neurons. Suppressing VVNs induces \emph{visual aphasia}: image-dependent performance drops sharply toward the blank-image regime while basic generation and image-irrelevant behavior remain largely intact. The effect generalizes across tasks, model families, and scales, and visual performance degrades when VVN activations are either suppressed or amplified. These results suggest that VVNs form a tightly calibrated mechanism that keeps visual evidence online rather than storing task-specific knowledge. This interpretation further motivates VVN-aware quantization, where protecting VVN-related weights improves low-bit accuracy at negligible memory overhead. Extensive experiments validate the proposed mechanism and demonstrate the practical value of VVN-aware low-bit quantization.
\end{abstract}

\begin{links}
    \link{Code}{https://github.com/cs-fisha/openVVNs}
\end{links}

\section{Introduction}

\begin{figure}[t]
\centering
\includegraphics[width=\columnwidth]{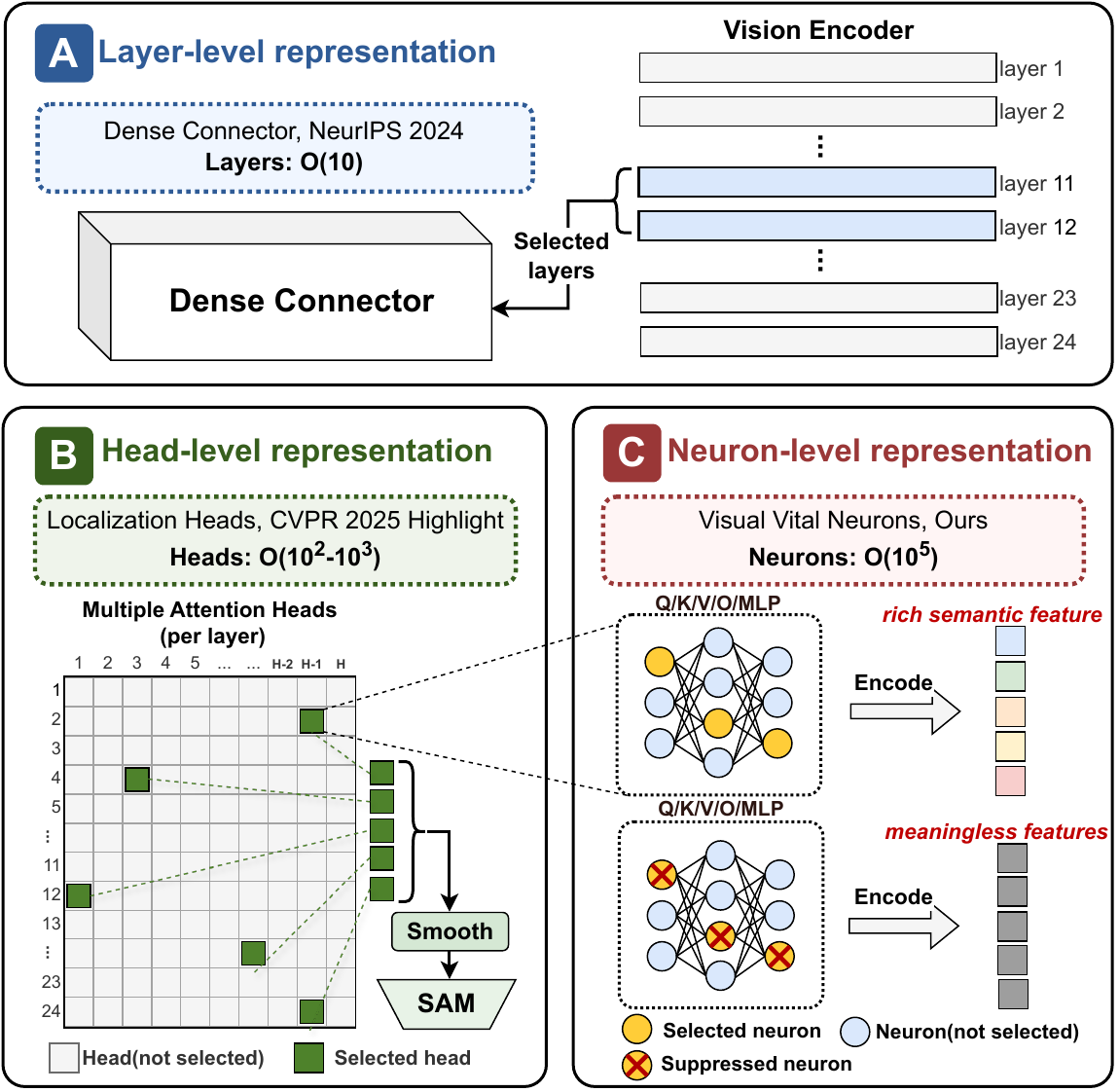}
\caption{From coarse- to fine-grained analysis of LVLM vision encoders. In the same 7B-scale model, analysis progresses from selecting among tens of layers, to hundreds or thousands of attention heads, and finally to hundreds of thousands of individual neurons. Our work operates at the finest granularity, identifying a sparse VVN set at neuron granularity.}
\label{fig:granularity_motivation}
\end{figure}

\begin{figure*}[t]
\centering
\includegraphics[width=\textwidth]{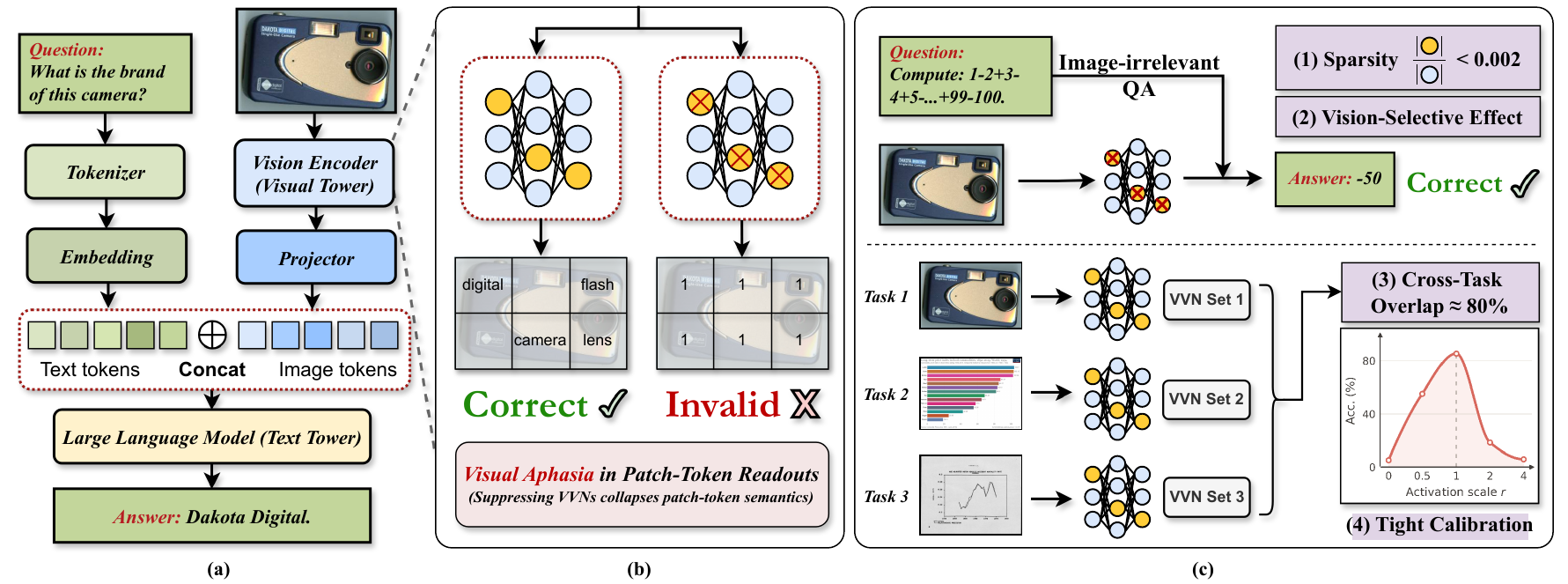}
\caption{Overview of Visual Vital Neurons (VVNs) and their key properties. (a) A standard LVLM architecture. (b) Suppressing a sparse VVN set disrupts the image-related semantics decoded from patch tokens, illustrating \emph{visual aphasia}. (c) VVNs combine four properties: extreme sparsity, vision-selective causal effects that preserve simple image-irrelevant behavior, substantial overlap among sets independently identified from different visual tasks, and a calibrated operating range in which either suppressing or amplifying their activations impairs visual performance.}
\label{fig:teaser}
\end{figure*}

Large vision-language models (LVLMs) support visual question answering, text recognition, chart reasoning, and document understanding by converting images into patch tokens that provide visual context for language generation \citep{alayrac2022flamingo,li2023blip2,liu2023llava,bai2023qwen,chen2024internvl}.
Existing fine-grained analyses typically localize task-specific visual skills, leaving underexplored a modality-level prerequisite: image evidence must remain available to downstream computation and continue to shape the model's outputs.
We call this capacity \emph{visual viability}; it is shared across visual tasks yet distinct from general text generation.
We therefore ask whether LVLMs contain a shared mechanism that sustains visual viability across diverse tasks.

Although visual viability is shared across tasks, its implementation need not be broad or redundant.
Motivated by sparse activation and functional localization \citep{bau2020individual,gurnee2023haystack,dai2022knowledge}, we hypothesize that visual viability is instead concentrated in a highly sparse set of shared pivots.
Testing this hypothesis requires a sufficiently local causal intervention.
As illustrated in Figure~\ref{fig:granularity_motivation}, research on LVLMs has progressed toward increasingly fine-grained analyses, from layers to attention heads. At the layer level, Dense Connector finds complementary information in different vision-encoder layers \citep{yao2024denseconnector}.
At the attention-head level, Localization Heads identifies a small number of heads associated with visual localization and cross-modal alignment \citep{kang2025localizationheads}.
However, intervening on an entire layer or head often disrupts multiple functions at once, obscuring whether degradation reflects selective loss of visual viability or broader damage.
Neuron-level intervention offers a more local causal diagnosis through controls matched in layer, module, and intervention count \citep{voita2019heads,geva2021transformer,antverg2022pitfalls}.
Existing neuron-level studies mainly associate units with semantics, knowledge, or individual tasks, while rarely testing which units preserve the overall usability of a modality \citep{geva2021transformer,dai2022knowledge,meng2022rome,tang2024language,song2024task,huo2024mmneuron}.
Testing this possibility is feasible in LVLMs because, as illustrated in Figure~\ref{fig:teaser}(a), the relative separation of visual and language pathways permits selective vision-side intervention \citep{alayrac2022flamingo,li2023blip2,liu2023llava}.
This yields our concrete causal test: does the vision encoder contain an extremely sparse, cross-task-consistent neuron set whose ablation strongly disrupts image-dependent behavior while preserving basic generation and image-irrelevant instruction following?

In this paper, we show that visual viability depends heavily on an extremely sparse set of vision-encoder neurons collectively necessary for multiple visual behaviors. Using only a few probe images, we identify these neurons and term them \emph{Visual Vital Neurons} (VVNs).
In Qwen3.5-9B \citep{qwen2026qwen35}, suppressing only 110 VVNs reduces TextVQA \citep{singh2019textvqa} accuracy from $85.0\%$ to $5.2\%$, near the $5.7\%$ blank-image level, whereas suppressing an equal number of layer- and module-matched random neurons leaves accuracy at $84.4\%$.
More importantly, the model remains fluent and follows image-irrelevant and text-only instructions, while its answers on visual benchmarks largely stop tracking the real image.
We call this selective failure \emph{visual aphasia}: the model can still speak, but what it sees can no longer reliably shape what it says.
For a more direct view of visual aphasia, Figure~\ref{fig:teaser}(b) schematically summarizes the patch-token readout pattern: after VVN suppression, decodable image-related words largely disappear, giving way to repetitive or semantically disorganized tokens.
We next distinguish between two possible roles: maintaining visual viability and storing task-specific knowledge. Our experiments support the former.
As Figure~\ref{fig:teaser}(c) shows, independently detected VVN sets overlap substantially across probe images and visual tasks, as expected for a shared visual mechanism rather than separate stores of task-specific knowledge.
The causal effect of VVN suppression generalizes across LVLM families, model scales, and seven visual benchmarks: targeted suppression consistently causes much larger within-model drops than matched-random suppression.
Furthermore, both suppressing and amplifying VVN activations impair visual performance.
Taken together, these results suggest that VVNs act not as concept-specific knowledge units, but as tightly calibrated pivots keeping vision online.

A useful mechanistic explanation should not merely account for observed phenomena but also generate testable predictions in a new application setting.
If VVNs are necessary for visual processing and must operate within a tightly calibrated range, quantization-induced perturbations to VVN-related weights should be more damaging than comparable perturbations to weights associated with matched-random neurons.
We turn this prediction into a VVN-aware protection prior for low-bit visual-weight quantization \citep{dettmers2022llmint8,xiao2023smoothquant,lin2024awq}: under a unified 200K-pixel low-bit deployment budget with equal protection overhead, preserving VVN-related weights at higher precision consistently and significantly outperforms unprotected W4 and 3-seed matched-random protection across Qwen3.5-0.8B and 9B and all three quantizers (visual fake W4, visual packed W4, and full ViT+LLM packed W4).
Yet their vital role in maintaining visual viability does not make VVNs privileged adaptation targets: directly fine-tuning them does not reliably outperform matched-random tuning or freezing the vision tower.
This asymmetry, where protection helps while rewriting need not, bounds the functional role of VVNs: they are necessary infrastructure for visual ability, not a shortcut for adding knowledge.
In this sense, VVNs act like the heart of the visual pathway: they keep vision alive, rather than serving as the seat of task knowledge.

Our contributions are threefold.
\begin{itemize}
\item \textbf{Concept.} We introduce visual viability and operationalize it with blank-image, matched-intervention, and image-irrelevant controls, separating modality-level visual disruption from task-specific errors and general generation failure.
\item \textbf{Mechanism.} We localize an extremely sparse VVN set at neuron granularity and characterize it through visual aphasia, cross-probe and cross-task stability, cross-model replication, and bidirectional scaling sensitivity.
\item \textbf{Application and scope.} We turn this explanation into a VVN-aware quantization-protection prior and, through its asymmetry with local fine-tuning, show that VVNs are calibrated visual infrastructure, not a knowledge shortcut.
\end{itemize}

\section{Related Work}

\paragraph{Visual mechanism analysis in LVLMs.}
Modern LVLMs combine a vision encoder, a cross-modal connector, and a language model, allowing image features to guide text generation \citep{alayrac2022flamingo,li2023blip2,liu2023llava,bai2023qwen,chen2024internvl}.
Recent studies examine how visual information travels through these components at the layer level (Dense Connector; \citealt{yao2024denseconnector}), attention-head level \citep{voita2019heads,kang2025localizationheads}, and token/register level \citep{jiang2025registers}.
Work on visual grounding, hallucination, and multimodal evaluation further shows that an LVLM may produce fluent answers while using image evidence poorly or incorrectly \citep{li2023pope,liu2023mmbench}.
These findings show that visual information is unevenly distributed along the vision-to-language pathway, yet existing analyses mainly focus on layers, heads, tokens, or outputs; we extend this inquiry to neuron-level causal intervention to test whether a sparse, cross-task-consistent set of vision neurons sustains image usability.

\paragraph{Neuron-level analysis, pruning, and low-bit quantization.}
Most neuron-level studies focus on language models, linking Transformer units to key-value memories, factual knowledge, language-specific skills, and sparse keystone effects \citep{geva2021transformer,dai2022knowledge,meng2022rome,tang2024language,song2024task,bau2020individual,gurnee2023haystack,tinybrains2026}, although high activation alone does not establish causality \citep{antverg2022pitfalls}.
In multimodal models, prior work identifies modality-sensitive neurons \citep{huo2024mmneuron} and shows that ablating sparse language-core neurons triggers global collapse \citep{can2026}.
In contrast, we define VVNs on the vision side through a selective causal signature: suppressing them strongly disrupts image-dependent behavior while preserving basic generation and image-irrelevant instruction following.
Our activation-based neuron ranking also relates to structured neuron importance in pruning \citep{molchanov2019pruning} and sensitivity-aware low-bit quantization for LLMs and VLMs \citep{dettmers2022llmint8,xiao2023smoothquant,frantar2023gptq,lin2024awq,li2025mbq}; unlike approaches needing large calibration sets or gradients, we test whether two unlabeled probes suffice for visual-weight protection.

\section{Method}

\paragraph{Overview.}
We (1) detect vision neurons that are strongly active and recurrent across a few probe images (summarized in Algorithm~\ref{alg:vvn_detection}), (2) verify selective visual disruption against matched-random, blank-image, and image-irrelevant controls, and (3) test activation calibration via rescaling, translating it into a low-bit quantization prior.

\paragraph{Neuron definition and candidate sites.}
Following channel-level Transformer analysis \citep{geva2021transformer,dai2022knowledge,tinybrains2026}, a \emph{neuron} denotes one output channel at a vision-encoder linear projection, providing a scalar activation per visual token.
At each vision layer $\ell\in\{1,\dots,L\}$, we record six site types: Q, K, and V neurons from fused QKV output, attention output projection, and the two MLP linear projections (plus gate/up where gated MLPs apply).
With inspected sites $\mathcal{M}_{\ell}$ and neuron count $d_{\ell,m}$ at site $(\ell,m)$, the candidate universe is
\begin{equation}
\mathcal{U}=\{(\ell,m,i): 1\!\leq\!\ell\!\leq\!L,\, m\!\in\!\mathcal{M}_{\ell},\, 1\!\leq\!i\!\leq\!d_{\ell,m}\}.
\label{eq:universe}
\end{equation}
For neuron $u=(\ell,m,i)$, image $x$, and visual token $t\in\{1,\dots,T_x\}$ with activation $a_u(x,t)$, we score $u$ by its mean absolute activation over visual tokens (requiring neither task labels nor backward passes):
\begin{equation}
s_u(x)\equiv s_{\ell,m,i}(x)=\frac{1}{T_x}\sum_{t=1}^{T_x}|a_{\ell,m,i}(x,t)|.
\label{eq:activation_scores}
\end{equation}

\paragraph{Detecting visual vital neurons.}
Given a small unlabeled probe set $\mathcal{I}$ (two images in main experiments), we rank neurons by $s_{\ell,m,i}(x)$ within each site $(\ell,m)$ per probe, where $\alpha$ is the per-site \emph{pre-intersection} fraction.
Let $\mathbf{s}_{\ell,m}(x)=(s_{\ell,m,i}(x))_{i=1}^{d_{\ell,m}}$ and $\operatorname{TopIdx}_k$ return the $k$ largest indices:
\begin{equation}
\begin{aligned}
k_{\ell,m}&=\max(1,\lfloor\alpha d_{\ell,m}\rfloor),\\
T_{\alpha}^{x,\ell,m}&=\left\{(\ell,m,i):
i\in\operatorname{TopIdx}_{k_{\ell,m}}(\mathbf{s}_{\ell,m}(x))\right\}.
\end{aligned}
\label{eq:site_top}
\end{equation}
Keeping only neurons selected across every probe yields
\begin{equation}
S_{\mathrm{vital}}=\bigcap_{x\in\mathcal{I}}
\left(\bigcup_{\ell=1}^{L}\ \bigcup_{m\in\mathcal{M}_{\ell}}T_{\alpha}^{x,\ell,m}\right).
\label{eq:vital_set}
\end{equation}
Cross-probe intersection filters for recurrent strong neurons, so $|S_{\mathrm{vital}}|$ depends on both $\alpha$ and probe agreement; Algorithm~\ref{alg:vvn_detection} outlines this full detection procedure.

\begin{algorithm}[t]
\caption{Detecting Visual Vital Neurons}
\label{alg:vvn_detection}
\begin{algorithmic}[1]
\Require probe set $\mathcal I$; candidate universe $\mathcal U$; pre-intersection fraction $\alpha$
\Ensure detected set $S_{\mathrm{vital}}$
\For{$x\in\mathcal I$}
    \State Compute $s_u(x)$ via Eq.~\eqref{eq:activation_scores}, $\forall u\in\mathcal U$
    \State $k_{\ell,m}\gets\max(1,\lfloor\alpha d_{\ell,m}\rfloor),\quad \forall\ell,\ m\in\mathcal M_\ell$
    \State $T_\alpha^x\gets\displaystyle\bigcup_{\ell=1}^{L}\bigcup_{m\in\mathcal M_\ell}T_\alpha^{x,\ell,m}$ using Eq.~\eqref{eq:site_top}
\EndFor
\State $S_{\mathrm{vital}}\gets\displaystyle\bigcap_{x\in\mathcal I}T_\alpha^x$
\State \Return $S_{\mathrm{vital}}$
\end{algorithmic}
\end{algorithm}

\paragraph{Causal test of visual viability.}
During the vision-encoder forward pass, we zero selected activations across all visual tokens \citep{voita2019heads,antverg2022pitfalls}:
\begin{equation}
\tilde{a}_{u}(x,t)=0,\quad u\in S_{\mathrm{vital}}.
\label{eq:ablation}
\end{equation}
Within each site $\mathcal{U}_{\ell,m}=\{(\ell,m,i):1\leq i\leq d_{\ell,m}\}$, we sample matched-random neurons from the VVN complement:
\begin{equation}
|S_{\mathrm{rand}}\cap\mathcal{U}_{\ell,m}|=|S_{\mathrm{vital}}\cap\mathcal{U}_{\ell,m}|,\quad
S_{\mathrm{rand}}\cap S_{\mathrm{vital}}=\varnothing.
\label{eq:random_match}
\end{equation}
We compare Vital-off ($f_{\mathrm{vital}}$) against Base ($f_{\mathrm{base}}$), matched Random-off ($f_{\mathrm{rand}}$), parameter-norm/activation baselines, and Blank (blank image).
For dataset $\mathcal{D}$ with metric $M$, the aphasia gap is
\begin{equation}
\Delta_{\mathrm{aph}}(\mathcal{D})=M(f_{\mathrm{rand}};\mathcal{D})-M(f_{\mathrm{vital}};\mathcal{D}).
\label{eq:aphasia_gap}
\end{equation}
A large positive $\Delta_{\mathrm{aph}}$ on visual benchmarks confirms that VVN suppression far exceeds matched-budget damage; on image-irrelevant $\mathcal{D}_{\mathrm{text}}$, small or negative $\Delta_{\mathrm{text}}=M(f_{\mathrm{base}};\mathcal{D}_{\mathrm{text}})-M(f_{\mathrm{vital}};\mathcal{D}_{\mathrm{text}})$ confirms intact text behavior.

\paragraph{Activation calibration.}
To test calibration, we rescale activations in $S$ by factor $r$ across all visual tokens (model $f_{S,r}$):
\begin{equation}
\begin{aligned}
\tilde{a}_{u}(x,t)&=r\,a_u(x,t),\quad u\in S,\\
g_S(r;\mathcal{D})&=M(f_{S,r};\mathcal{D}).
\end{aligned}
\label{eq:rescale}
\end{equation}
A peak near $r=1$ shows that both attenuation and amplification hurt accuracy, distinguishing a calibrated pivot from an ordinary positive feature.

\paragraph{Mechanism-guided applications.}
The narrow working range predicts that quantization noise around VVNs should be especially harmful.
We test this prediction with weight-only low-bit quantization \citep{dettmers2022llmint8,xiao2023smoothquant,lin2024awq} using group size 128 for both symmetric RTN fake quantization and affine UINT4 packed weights.
Visual attention and MLP weights are quantized group-wise to W4, while a tiny BF16 budget (0.166--0.194\% of scoped visual-weight scalars) protects VVN producer rows and direct consumer columns from value to the attention output projection and from FC1 to FC2; for packed weights, quantization errors at protected entries are stored as sparse BF16 residuals and added to the packed output.
Random protection matches layers, sites, neuron counts, and BF16 scalars.
We evaluate both visual-only W4 (non-visual weights in BF16) and ViT+LLM packed W4 (activations and unlisted components remain BF16).
For fine-tuning, the LLM is trainable in every variant while visual parameters are frozen, restricted to VVNs, restricted to a matched-random set, or fully trainable.

\paragraph{Statistical analysis.}
Paired bootstrap 95\% CIs resample indices with replacement within each task, apply them to both conditions, and average task gaps over $B=20{,}000$ runs.

\begin{table*}[t]
\centering
\small
\setlength{\tabcolsep}{1.4pt}
\begin{tabular}{@{}l@{\hspace{4.5pt}}lccccccc@{\hspace{8pt}}l@{\hspace{4.5pt}}lccccccc@{}}
\toprule
Model & Setting & TVQA & OCR & Doc & Chart & VQA & GQA & MMB &
Model & Setting & TVQA & OCR & Doc & Chart & VQA & GQA & MMB \\
\cmidrule(r{4pt}){1-9}\cmidrule(l{4pt}){10-18}
\multirow{4}{*}{Qwen3.5-9B} & Base & 85.0 & 88.6 & 94.1 & 76.6 & 79.5 & 67.0 & 85.8 & \multirow{4}{*}{Qwen2.5-VL-7B} & Base & 79.7 & 86.0 & 91.1 & 74.4 & 64.1 & 48.6 & 85.0 \\
 & Rand. & 85.0 & 85.6 & 93.7 & 76.8 & 78.8 & 67.0 & 84.8 &  & Rand. & 80.1 & 84.4 & 90.1 & 74.6 & 62.6 & 49.0 & 83.6 \\
 & Vital & 6.0 & 1.4 & 9.2 & 18.2 & 39.6 & 35.2 & 25.0 &  & Vital & 2.8 & 1.2 & 5.3 & 9.4 & 8.4 & 6.8 & 22.8 \\
 & Blank & 5.7 & 0.6 & 9.2 & 18.2 & 37.7 & 34.6 & 21.6 &  & Blank & 4.5 & 1.0 & 6.8 & 9.4 & 12.8 & 14.0 & 25.6 \\
\cmidrule(r{4pt}){1-9}\cmidrule(l{4pt}){10-18}
\multirow{4}{*}{Qwen3.5-2B} & Base & 77.7 & 83.8 & 88.5 & 65.2 & 77.5 & 63.8 & 76.0 & \multirow{4}{*}{LLaVA-OV-8B} & Base & 78.1 & 74.0 & 81.8 & 72.2 & 78.0 & 62.6 & 83.2 \\
 & Rand. & 77.8 & 82.0 & 88.2 & 65.4 & 77.2 & 62.6 & 76.0 &  & Rand. & 78.1 & 74.6 & 83.0 & 72.4 & 77.8 & 63.2 & 83.8 \\
 & Vital & 7.3 & 0.6 & 6.9 & 17.2 & 39.4 & 33.0 & 16.2 &  & Vital & 7.6 & 2.2 & 7.6 & 17.0 & 43.6 & 36.8 & 32.6 \\
 & Blank & 8.9 & 1.4 & 6.9 & 16.6 & 37.2 & 31.8 & 15.8 &  & Blank & 7.3 & 2.6 & 8.7 & 19.4 & 38.5 & 32.4 & 23.6 \\
\cmidrule(r{4pt}){1-9}\cmidrule(l{4pt}){10-18}
\multirow{4}{*}{Qwen3.5-0.8B} & Base & 67.8 & 77.2 & 84.4 & 57.2 & 71.4 & 58.0 & 65.8 & \multirow{4}{*}{LLaVA-1.5-7B} & Base & 48.9 & 28.2 & 21.3 & 24.8 & 73.0 & 67.8 & 60.2 \\
 & Rand. & 67.0 & 77.0 & 84.2 & 58.6 & 71.8 & 56.2 & 66.2 &  & Rand. & 48.8 & 28.6 & 21.1 & 24.2 & 72.9 & 67.0 & 60.0 \\
 & Vital & 6.8 & 0.2 & 5.6 & 17.6 & 33.5 & 32.4 & 11.2 &  & Vital & 6.9 & 1.8 & 1.9 & 3.6 & 35.8 & 38.2 & 12.6 \\
 & Blank & 4.1 & 0.4 & 6.0 & 15.4 & 35.2 & 33.2 & 14.8 &  & Blank & 3.0 & 2.0 & 5.1 & 15.4 & 35.7 & 35.4 & 15.2 \\
\cmidrule(r{4pt}){1-9}\cmidrule(l{4pt}){10-18}
\multirow{4}{*}{Qwen3-VL-8B} & Base & 71.7 & 85.2 & 91.8 & 75.0 & 80.8 & 67.8 & 87.0 & \multirow{4}{*}{MiniCPM-V-4.6} & Base & 69.9 & 79.8 & 83.0 & 61.2 & 67.2 & 52.0 & 76.0 \\
 & Rand. & 72.7 & 85.0 & 91.7 & 75.0 & 81.0 & 67.2 & 86.8 &  & Rand. & 69.8 & 79.2 & 83.2 & 63.2 & 65.0 & 52.4 & 75.2 \\
 & Vital & 2.9 & 0.2 & 6.5 & 16.0 & 40.1 & 33.2 & 22.4 &  & Vital & 2.8 & 0.0 & 4.1 & 12.4 & 21.2 & 21.4 & 20.0 \\
 & Blank & 2.5 & 0.2 & 6.8 & 16.0 & 35.5 & 31.4 & 22.2 &  & Blank & 1.3 & 0.2 & 3.2 & 9.0 & 21.2 & 17.8 & 17.0 \\
\bottomrule
\end{tabular}
\caption{Task-specific scores (0--100) under activation-off on seven benchmarks (TVQA: TextVQA). For each of eight LVLMs, Base is compared with Vital-off (Vital), layer- and module-matched Random-off (Rand.), and Blank. The duplicated benchmark columns form two side-by-side model blocks.}
\label{tab:main_qwen35}
\end{table*}

\section{Experiments and Results}

\subsection{Models and Benchmarks}

We study Qwen3.5-0.8B/2B/9B \citep{qwen2026qwen35} in detail and test transfer across Qwen3-VL-8B \citep{qwen2025qwen3vl}, Qwen2.5-VL-7B \citep{yang2025qwen25vl}, LLaVA-1.5-7B and OneVision-8B \citep{liu2024llava15,li2024llavaonevision}, MiniCPM-V-4.6/Thinking \citep{yao2024minicpmv,openbmb2026minicpmv46}, InternVL3.5-1B/8B \citep{wang2025internvl35}, GLM-4.6V-Flash \citep{zai2026glm46v}, and DeepSeek-VL-7B \citep{lu2024deepseekvl}.
Seven benchmarks cover text reading (TextVQA, OCRBench/OCR; \citealt{singh2019textvqa,liu2023ocrbench}), document/chart reasoning (DocVQA/Doc, ChartQA/Chart; \citealt{mathew2021docvqa,masry2022chartqa}), and general VQA (VQAv2/VQA, GQA, MMBench/MMB; \citealt{antol2015vqa,goyal2017vqav2,hudson2019gqa,liu2023mmbench}).
All evaluations use strict official metrics without LLM judges (VQA soft accuracy, OCR strict accuracy, ANLS, relaxed accuracy, exact match, and circular multiple-choice; LLaVA-1.5-7B TextVQA uses the image-only protocol without OCR tokens; \citealt{li2025vocot}), reported on 0--100 with matched inputs and greedy decoding.
Quantization evaluates the first four tasks on the exact main-table 500-question slices.
Full 13-model tables, additional controls, qualitative readouts, and protocols appear in the Supplementary Material; code and logs are released online.

\subsection{A Sparse Intervention Induces Visual Aphasia}

Table~\ref{tab:main_qwen35} presents the core causal result (using $\alpha=0.002$ for Qwen3.5-0.8B/9B and $\alpha=0.004$ for the other six models): on Qwen3.5-9B, Vital-off drops TextVQA from $85.0\%$ to $6.0\%$ (close to Blank $5.7\%$; $110$ VVNs at $\alpha=0.0005$ already reach $5.2\%$), whereas matched Random-off stays at $85.0\%$.
The same contrast holds across all eight main-table LVLMs and every benchmark group: Random-off stays near Base ($\le 0.5\pp$ 3-seed SD on the four-task mean), whereas Vital-off collapses toward Blank; all five additional models exhibit the same targeted drop.
On Qwen3.5-9B, the four-task image-dependent mean drops from $86.1\%$ to $8.7\%$, and all eight paired bootstrap 95\% CIs for Random-off vs.\ Vital-off lie far above zero (lowest bound $+25.22\pp$).
Because matched interventions control both neuron count and layer--module site, this repeated gap isolates neuron identity rather than intervention size as the cause of visual collapse.
Additional ablation controls (Table~\ref{tab:controls_summary}) further verify that neuron-level VVN targeting produces a much larger visual drop than ablating a single attention head or an entire vision layer at the same neuron budget, and outperforms norm, gradient, activation$\times$gradient, and single-neuron rankings.

\paragraph{The model can still speak.}
Replacing TextVQA questions with 500 image-irrelevant arithmetic instructions (with images kept present), Table~\ref{tab:text_control} shows Vital-off retains 98.4--99.2\% accuracy across three Qwen models despite $68.8$--$79.0\pp$ TextVQA drops.
Text-only MMLU \citep{hendrycks2021mmlu} (114 questions across 57 subjects on Qwen3.5-9B) also yields identical 75.4\% accuracy and 114/114 identical answers under VVN suppression, confirming vision selectivity.

\begin{table}[t]
\centering
\begin{tabular*}{\columnwidth}{@{\extracolsep{\fill}}cccc@{}}
\toprule
Model & Base & Vital-off & TextVQA drop \\
\midrule
Qwen3-VL-8B & 98.4 & 99.0 & 68.8 \\
Qwen3.5-2B & 97.4 & 98.4 & 70.4 \\
Qwen3.5-9B & 98.4 & 99.2 & 79.0 \\
\bottomrule
\end{tabular*}
\caption{Image-irrelevant accuracy (\%) with TextVQA images present. Vital-off preserves arithmetic instruction following despite the TextVQA drop (percentage points).}
\label{tab:text_control}
\end{table}

\subsection{VVNs Recur Across Probes and Tasks}

Table~\ref{tab:overlap} evaluates VVN recurrence on Qwen3.5-9B across probe counts (1--4 TextVQA images), random two-probe TextVQA pairs, independent two-image sets from four datasets (TextVQA, OCRBench, DocVQA, ChartQA), and size-matched controls.
While the $1.000$ overlap across probe counts 1--4 follows structurally from nested intersections ($S_{k+1}\subseteq S_k$), independent two-probe resampling (overlap $0.818$) and four-dataset probes (overlap $0.729$) confirm strong recurrence (TextVQA vs.\ GQA at $\alpha=0.002$ similarly shares 192 neurons, overlap $0.741$).
By contrast, size-matched random and high-norm sets reach only $0.002$ and $0.091$ overlap, showing that VVNs track recurring visual activity rather than probe identity or parameter norm.

\begin{table}[t]
\centering
\begin{tabular*}{\columnwidth}{@{\extracolsep{\fill}}ccc@{}}
\toprule
Comparison & Jaccard & Overlap coef. \\
\midrule
TextVQA probe count (1--4) & 0.717 & 1.000 \\
TextVQA two-probe groups & 0.672 & 0.818 \\
Two probes per dataset & 0.463 & 0.729 \\
Random vs. two-probe VVN & 0.001 & 0.002 \\
High-norm vs. two-probe VVN & 0.047 & 0.091 \\
\bottomrule
\end{tabular*}
\caption{VVN-set stability for Qwen3.5-9B across probe settings and controls. Nested probe counts (1--4) yield 1.000 overlap by construction; resampled pairs and four-dataset sets test independent recurrence.}
\label{tab:overlap}
\end{table}

\subsection{Blank-Like Failure Emerges at a Tiny Budget}

\begin{figure*}[t]
\centering
\includegraphics[width=0.90\textwidth]{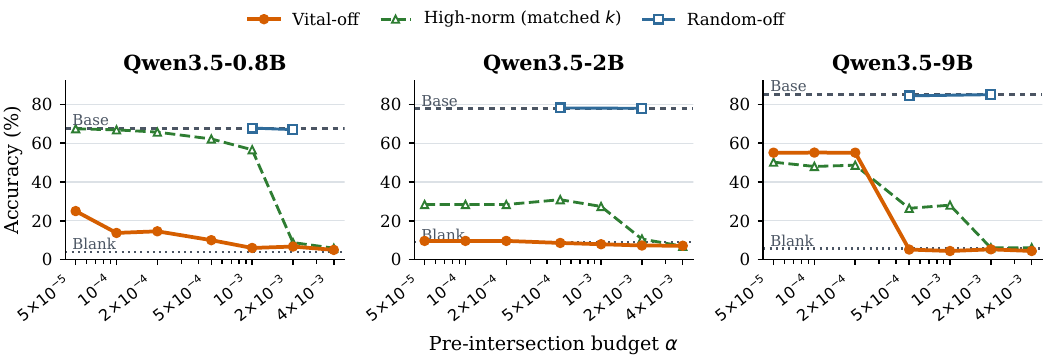}
\caption{Vital-off dose response on TextVQA-500. Dashed: Base; dotted: Blank; squares: Random-off.}
\label{fig:alpha}
\end{figure*}

We next sweep the VVN budget $\alpha$ on TextVQA-500 to measure how concentrated this shared mechanism is.
Figure~\ref{fig:alpha} reveals a sharp dose response: Qwen3.5-2B and 9B fall into the blank-image range after suppressing only 110 neurons ($\alpha=0.0005$: $8.6\%$ and $5.2\%$), while 0.8B reaches the same regime with 64 neurons by $\alpha=0.001$ ($6.0\%$).
Across all tested budgets, Random-off remains near Base, confirming that neuron identity, not count, drives collapse.

\paragraph{High-norm baseline on matched 500 questions.}
Table~\ref{tab:highnorm_compact} compares VVN selection against weight $L_2$-norm ranking on the exact same 500 TextVQA questions and site-matched neuron counts $k$ (with full sweep curves in Figure~\ref{fig:alpha}).
At the VVN stopping budget ($k=64$ for 0.8B; $k=110$ for 2B/9B), high-norm ablation still retains $56.6\%$, $30.9\%$, and $26.4\%$ accuracy, and requires $2.7\times$--$5.0\times$ more neurons ($k=191$, $547$, and $295$) to match VVN's blank-like floor.
VVN detection therefore isolates sensitive visual neurons far more efficiently than parameter magnitude alone.

\begin{table}[t]
\centering
\setlength{\tabcolsep}{2.5pt}
\begin{tabular*}{\columnwidth}{@{\extracolsep{\fill}}lccccc@{}}
\toprule
Model & $k_{\text{VVN}}$ & VVN & Norm@$k_{\text{VVN}}$ & $k_{\text{Norm}}$ & Ratio \\
\midrule
Qwen3.5-0.8B & 64 & 6.0 & 56.6 & 191 & $3.0\times$ \\
Qwen3.5-2B   & 110 & 8.6 & 30.9 & 547 & $5.0\times$ \\
Qwen3.5-9B   & 110 & 5.2 & 26.4 & 295 & $2.7\times$ \\
\bottomrule
\end{tabular*}
\caption{Unified TextVQA-500 comparison with site-matched counts. Norm@$k_{\text{VVN}}$ ablates $k_{\text{VVN}}$ neurons by weight $L_2$ norm; $k_{\text{Norm}}$: count needed to match VVN's floor.}
\label{tab:highnorm_compact}
\end{table}

\subsection{Vital Neurons Have a Narrow Working Range}

\begin{figure*}[t]
\centering
\includegraphics[width=0.90\linewidth]{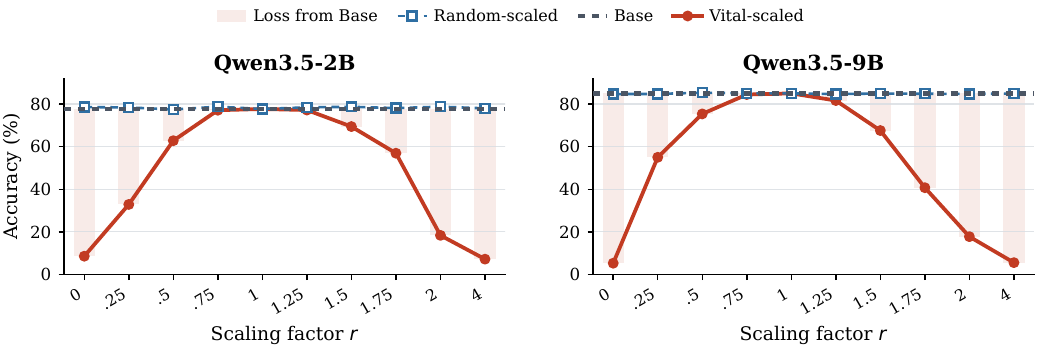}
\caption{Activation rescaling on TextVQA-500 ($110$ neurons per model). Vital-scaled peaks near $r=1$ and falls in either direction, while Random-scaled stays flat; $r=0$ equals activation-off.}
\label{fig:rescaling}
\end{figure*}

The sparse causal effect suggests a stronger property than ordinary positive features: VVNs may require a tightly calibrated activation range.
Rescaling 110 VVNs in Qwen3.5-2B and 9B ($\alpha=0.0005$), Figure~\ref{fig:rescaling} shows that Vital-scaled accuracy peaks near the pretrained scale ($r=1.0$: $77.7\%$ and $85.0\%$, matching Table~\ref{tab:main_qwen35}) and collapses under either attenuation or amplification, whereas matched Random-scaled curves stay flat across the full range.
This non-monotonic response identifies VVNs as calibrated pivots whose learned operating point keeps visual evidence online.

\subsection{The Mechanism Predicts Where Precision Matters}

Because VVNs are tightly calibrated, quantization noise on VVN-connected weights should be disproportionately costly.
Table~\ref{tab:quant_packed_full} evaluates packed weight-only affine UINT4/G128 ViT+LLM quantization under a unified 200K-pixel visual deployment budget ($200{,}704$ px) that bounds activation memory during low-bit serving while keeping the exact Table~\ref{tab:main_qwen35} 500-question slices, prompts, decoding, and scorers identical across BF16, W4, +VVN, and equal-budget 3-seed +Random.
On Qwen3.5-0.8B, +VVN improves every task over W4, raising the four-task mean by $+2.8\pp$ ($50.4\to 53.2$, 95\% CI $[+1.72, +3.88]$) and beating 3-seed +Random ($50.5\pm 0.1$) by $+2.7\pp$ ($[+1.63, +3.72]$).
On Qwen3.5-9B, +VVN recovers $+1.2\pp$ over W4 ($73.4\to 74.7$, $[+0.25, +2.24]$, including $+3.6\pp$ on DocVQA) and beats 3-seed +Random ($73.5\pm 0.1$) by $+1.2\pp$ ($[+0.24, +2.09]$).
Table~\ref{tab:quant_memory} further reports steady ViT+LLM memory, dual-replica serving throughput, and the remaining two W4 quantizers under the same 200K-pixel protocol: protected residuals add $<0.002$ GB while saving $0.89$ GB (0.8B) and $10.69$ GB (9B), enabling two concurrent 9B replicas on one 32 GB device for $1.64\times$ throughput over single-replica BF16.
Across both visual fake W4 and visual-only packed W4, +VVN replicates statistically significant gains over W4 and 3-seed +Random at both scales (all six model--quantizer settings significant), and also outperforms equal-budget norm and quantization-error priors on 0.8B TextVQA (Table~\ref{tab:controls_summary}).

\begin{table}[t]
\centering
\small
\setlength{\tabcolsep}{2.5pt}
\begin{tabular*}{\columnwidth}{@{\extracolsep{\fill}}clcccc@{}}
\toprule
Model & Task & BF16 & W4 & +VVN & +Rand. (3-seed) \\
\midrule
\multirow{5}{*}{0.8B}
 & TextVQA & 57.6 & 49.8 & \textbf{51.9} & 50.1$\pm$0.3 \\
 & OCR & 76.2 & 65.2 & \textbf{66.2} & 64.5$\pm$0.3 \\
 & Doc & 52.8 & 38.0 & \textbf{42.9} & 38.8$\pm$0.1 \\
 & Chart & 55.6 & 48.6 & \textbf{51.8} & 48.8$\pm$0.2 \\
 & Mean & 60.6 & 50.4 & \textbf{53.2} & 50.5$\pm$0.1 \\
\midrule
\multirow{5}{*}{9B}
 & TextVQA & 74.6 & 69.7 & \textbf{70.7} & 69.4$\pm$0.2 \\
 & OCR & 87.6 & 82.4 & \textbf{83.2} & 81.9$\pm$0.5 \\
 & Doc & 78.7 & 69.7 & \textbf{73.4} & 70.7$\pm$0.5 \\
 & Chart & 74.6 & 71.8 & 71.4 & \textbf{72.0}$\pm$0.4 \\
 & Mean & 78.9 & 73.4 & \textbf{74.7} & 73.5$\pm$0.1 \\
\bottomrule
\end{tabular*}
\caption{Packed weight-only affine UINT4/G128 ViT+LLM results for Qwen3.5 (0--100) under a unified 200K-pixel budget (identical 500-question slices, prompts, decoding, and scoring as Table~\ref{tab:main_qwen35}). +VVN and 3-seed +Rand.\ (mean$\pm$SD, seeds $\{0,1,2\}$) protect equal BF16 visual scalars. Means/gaps are unrounded; bold marks best W4.}
\label{tab:quant_packed_full}
\end{table}

\begin{table}[t]
\centering
\small
\setlength{\tabcolsep}{1.8pt}
\begin{tabular*}{\columnwidth}{@{\extracolsep{\fill}}lccccc@{}}
\toprule
Setting & BF16 & W4 & +VVN & +Rand. & Gain/Saved \\
\midrule
Fake W4 (0.8B) & 60.6 & 51.5 & \textbf{55.1} & 51.7$\pm$0.4 & $+3.4$ \\
Fake W4 (9B) & 78.9 & 75.5 & \textbf{77.8} & 75.6$\pm$0.2 & $+2.2$ \\
Vis.\ pack (0.8B) & 60.6 & 54.9 & \textbf{56.6} & 54.6$\pm$0.1 & $+2.0$ \\
Vis.\ pack (9B) & 78.9 & 76.8 & \textbf{78.1} & 76.9$\pm$0.1 & $+1.2$ \\
\midrule
Mem.\ 0.8B (GB) & 1.75 & 0.86 & 0.86 & 0.86 & 0.89 GB \\
Mem.\ 9B (GB) & 18.83 & 8.14 & 8.14 & 8.14 & 10.69 GB \\
9B tok/s (32 GB) & 12.30 & --- & \textbf{20.14} & --- & $1.64\times$ \\
\bottomrule
\end{tabular*}
\caption{Cross-quantizer W4 four-task means (200K-px; Gain: +VVN minus 3-seed +Rand.), steady memory (GB; residuals $<0.002$ GB), and 9B 32 GB tok/s (BF16$\times$1 vs.\ +VVN$\times$2).}
\label{tab:quant_memory}
\end{table}

\paragraph{Preservation and adaptation serve different roles.}
TextVQA-10K fine-tuning provides a complementary role test under the main-table protocol (Table~\ref{tab:controls_summary}): updating LLM+VVN improves over Base but does not outperform LLM-only, matched-random, or full fine-tuning on four-task means, confirming VVNs are calibrated visual infrastructure rather than a knowledge shortcut.

\begin{table}[t]
\centering
\small
\setlength{\tabcolsep}{1.8pt}
\begin{tabular*}{\columnwidth}{@{\extracolsep{\fill}}ll@{}}
\toprule
Control / Setting & Measured result \\
\midrule
Ranking (9B, $k\!=\!110$) & \textbf{VVN 5.2} / Abl.\ 14.5 / Norm 26.4 \\
\quad\emph{cont.}\ (grad-based) & Act$\times$Grad 32.6 / Grad 83.0 \\
Head / Layer (9B) & \textbf{47.0} vs.\ 84.5 / \textbf{5.2} vs.\ 67.1 \\
Mag.\ ctrls (9B, $k\!=\!110$) & HighAct 13.3 / NearRMS 21.0 \\
Image-swap (0.8B / 9B) & 98$\to$17\% / 96$\to$57\% \\
CLIP-L/14 (CIFAR-100) & 76.3 / \textbf{1.1} / 76.6 (Base/VVN/Rand.) \\
DINOv2-S (CIFAR-100) & 78.3 / \textbf{2.0} / 79.2 (Base/VVN/Rand.) \\
W4 priors (0.8B TVQA) & \textbf{+VVN 51.9} / Norm 49.7 / QErr 49.3 \\
FT 0.8B/2B (+VVN) & 73.2/80.3 (others 73.5--73.8/80.0--80.7) \\
\bottomrule
\end{tabular*}
\caption{Mechanistic, prior, and FT controls (0--100). Ranking, Mag.\ (equal-energy attenuation: VVN 77.6 vs.\ other 17.8), and Head/Layer ($k\!=\!72$/$10\text{k}$; VVN vs.\ 1 unit) use 9B TextVQA (Base 85.0); Image-swap: change \%; CIFAR-100: 1k; FT: mean vs.\ LLM-only/+Rand./Full.}
\label{tab:controls_summary}
\end{table}

\section{Discussion}

Together, our results establish visual viability as a distinct, unusually concentrated causal mechanism.
Suppressing only 64 or 110 selected neurons drives visual scores into the blank-image regime across Qwen3.5 scales, whereas location- and count-matched random interventions preserve original accuracy across multiple seeds.
Meanwhile, 98.4--99.2\% image-irrelevant accuracy and unchanged text-only MMLU confirm that the language decoder remains intact after visual processing is disrupted.

This causal separation makes visual viability a distinct object of study: it keeps vision usable before downstream skills can read, reason about, or describe it.

Additional mechanistic controls (Table~\ref{tab:controls_summary}; full details in the Supplementary Material) further clarify its scope.
First, image-swap probes sharply reduce image-conditioned answer changes without eliminating all visual signal, characterizing visual aphasia as severe loss of usable evidence rather than total erasure.
Second, non-VVN high-activation, nearest-RMS, and equal-energy controls confirm that activation magnitude contributes substantially to the causal effect.
Third, analogous sparse vital neurons appear in standalone CLIP \citep{radford2021clip} and DINOv2 \citep{oquab2024dinov2} ViTs on CIFAR-100 \citep{krizhevsky2009cifar}, showing the phenomenon predates multimodal alignment while our study establishes its LVLM viability role; how pretraining and alignment shape them remains future work.
Finally, this calibrated-pivot account connects mechanism directly to practice: allocating $<0.002$ GB of VVN-guided BF16 residuals consistently improves W4 accuracy across all six Qwen3.5 settings while keeping full memory savings, whereas fine-tuning separates preservation from adaptation: a neuron set can keep vision online without being a privileged site for writing new task knowledge.

\section{Conclusion}

We identify Visual Vital Neurons (VVNs), an extremely sparse, cross-task-consistent set of vision-encoder neurons that sustains image usability in LVLMs.
Using only two unlabeled probe images, our method localizes them at neuron granularity; suppressing a tiny VVN set induces visual aphasia across model families, scales, and seven benchmarks while matched-random, image-irrelevant, and text-only controls confirm that basic language generation remains intact.
Cross-probe overlap and the degradation caused by both attenuation and amplification characterize VVNs as tightly calibrated visual infrastructure rather than task-specific knowledge stores.
This mechanism directly guides low-bit precision allocation, recovering W4 accuracy over equal-budget random protection at negligible memory overhead, while fine-tuning experiments delineate the boundary between preserving visual infrastructure and learning new task skills.

\section*{Acknowledgments}
This work was supported in part by the National Natural Science Foundation of China under Grant 62625309 and in part by the Youth Innovation Promotion Association of CAS.

{\small
\bibliography{references}
}

\clearpage
\raggedbottom
\makeatletter
\setlength{\@fptop}{0pt}
\setlength{\@fpsep}{10pt plus 2pt minus 2pt}
\setlength{\@fpbot}{0pt plus 1fil}
\makeatother
\twocolumn[{%
  \begin{center}
    {\LARGE\bf Visual Vital Neurons: Supplementary Material\par}
    \vspace{1.2em}
  \end{center}
}]
\section{Supplementary Overview}

This supplement follows the evidence chain of the main paper and adds the material needed to inspect each claim in full.
It first separates visual preservation from task adaptation and verifies the causal gap with paired bootstrap statistics across all eight main-table LVLMs.
It then tests VVN-guided precision allocation under alternative quantizers, informed priors, and a second backbone, before reporting the complete 13-model cross-family tables, three-seed Random-off stability, exact sensitivity values, additional mechanistic and standalone-ViT controls, and dual-instance deployment throughput.
Finally, qualitative examples and patch-token readouts make visual aphasia directly visible, while the closing protocol section records the settings needed for reproduction.

Throughout the supplement, Base denotes the original model, Blank replaces the input image with a blank image, and Vital-off or Random-off zeros the selected vision-encoder neurons across all visual tokens during the forward pass.

\section{Preservation, Adaptation, and Statistical Stability}

\paragraph{Different roles for preservation and adaptation.}
Table~\ref{tab:ft} tests whether the neurons that preserve visual viability are also privileged locations for learning new task behavior.
All variants are trained on TextVQA-10K and evaluated on TextVQA, OCRBench, DocVQA, and ChartQA under the exact main-table protocol without activation intervention.
TextVQA measures in-domain adaptation, while the other three tasks test transfer to different forms of visual reading and reasoning.
Across both model scales, multiple tuning choices improve the four-task mean, while restricting visual updates to VVNs does not outperform matched-random tuning or LLM-only tuning. This supports a clear role separation: VVNs form calibrated visual infrastructure to preserve, whereas new task behavior is learned through broader trainable parameters.

\begin{supplementtable}
\centering
\small
\setlength{\tabcolsep}{1.8pt}
\begin{tabular*}{\columnwidth}{@{\extracolsep{\fill}}llccccc@{}}
\toprule
Model & Variant & TVQA & OCR & Doc & Chart & Mean \\
\midrule
\multirow{6}{*}{0.8B}
& Base & 67.8 & 77.2 & 84.4 & 57.2 & 71.6 \\
& Full FT & 74.7 & 78.6 & 83.8 & 56.8 & 73.5 \\
& LLM+VVN & 74.6 & 77.4 & 82.4 & 58.4 & 73.2 \\
& LLM+Rand. & 74.9 & 78.6 & 83.7 & 57.4 & 73.6 \\
& LLM only & 75.6 & 77.6 & 83.2 & 59.0 & 73.8 \\
& ViT only & 68.9 & 79.2 & 84.8 & 55.8 & 72.2 \\
\midrule
\multirow{7}{*}{2B}
& Base & 77.7 & 83.8 & 88.5 & 65.2 & 78.8 \\
& Full FT & 82.1 & 83.8 & 88.9 & 65.0 & 80.0 \\
& LLM+VVN & 83.0 & 83.0 & 87.8 & 67.4 & 80.3 \\
& LLM+Rand. & 83.1 & 83.0 & 89.3 & 66.6 & 80.5 \\
& LLM only & 82.5 & 83.8 & 89.5 & 67.0 & 80.7 \\
& ViT only & 77.4 & 81.8 & 86.8 & 64.4 & 77.6 \\
& VVN only & 77.8 & 83.8 & 88.4 & 64.8 & 78.7 \\
\bottomrule
\end{tabular*}
\caption{Fine-tuning boundary for Qwen3.5-0.8B/2B after TextVQA-10K training under the unified main-table evaluation protocol (0--100; TVQA: TextVQA). TextVQA is in-domain and the other datasets test transfer; in LLM+VVN/Rand., the LLM and the named visual subset are trainable.}
\label{tab:ft}
\end{supplementtable}

\paragraph{The causal gap is statistically stable.}
The paired analysis uses TextVQA, OCRBench, DocVQA, and ChartQA under the main activation-off protocol.
Table~\ref{tab:bootstrap} reports the Random-off--Vital-off gap for all eight main-table models, and every 95\% confidence interval remains far above zero.
Confidence intervals use 20,000 paired bootstrap resamples (seed 20260628), with shared resampled indices for the two conditions within each task before equally averaging the task-wise gaps.

\begin{supplementtable}
\centering
\fontsize{10}{12}\selectfont
\setlength{\tabcolsep}{2pt}
\begin{tabular*}{\columnwidth}{@{\extracolsep{\fill}}ccccc@{}}
\toprule
Model & Random & Vital & Gap & 95\% CI \\
\midrule
Qwen3.5-9B & 85.3 & 8.7 & 76.6 & [74.72, 78.38] \\
Qwen2.5-VL-7B & 82.3 & 4.7 & 77.6 & [75.82, 79.41] \\
Qwen3-VL-8B & 81.1 & 6.4 & 74.7 & [72.81, 76.52] \\
Qwen3.5-2B & 78.3 & 8.0 & 70.4 & [68.44, 72.25] \\
MiniCPM-V-4.6 & 73.9 & 4.8 & 69.0 & [67.00, 71.01] \\
LLaVA-OV-8B & 77.0 & 8.6 & 68.4 & [66.42, 70.38] \\
Qwen3.5-0.8B & 71.7 & 7.6 & 64.1 & [62.07, 66.19] \\
LLaVA-1.5-7B & 30.7 & 3.6 & 27.1 & [25.22, 29.01] \\
\bottomrule
\end{tabular*}
\caption{Paired bootstrap 95\% confidence intervals for the four-task aggregate Random-off--Vital-off score gap across all eight main-table LVLMs (points; 20,000 resamples, seed 20260628; gaps are computed from unrounded scores). Every interval is far above zero.}
\label{tab:bootstrap}
\end{supplementtable}

\section{VVN-Guided Precision Allocation Beyond the Main Setting}

\paragraph{Alternative visual quantizers.}
Table~\ref{tab:quant_fake} uses symmetric W4/G128 fake quantization under the same unified 200K-pixel quantization protocol as main Table~\ref{tab:quant_packed_full} (sharing identical BF16 baselines: $60.6$ for 0.8B and $78.9$ for 9B).
VVN protection significantly improves the four-task mean over 3-seed matched-random protection at both Qwen3.5 scales ($+3.4\pp$, 95\% CI $[+2.27, +4.52]$ on 0.8B; $+2.2\pp$, $[+1.29, +3.15]$ on 9B).

\begin{supplementtable}
\centering
\fontsize{9}{11}\selectfont
\setlength{\tabcolsep}{2.5pt}
\begin{tabular*}{\columnwidth}{@{\extracolsep{\fill}}cccccc@{}}
\toprule
Model & BF16 & W4 & +VVN & +Random (3-seed) & Gap \\
\midrule
0.8B & 60.6 & 51.5 & \textbf{55.1} & 51.7$\pm$0.4 & $+3.4$ \\
9B   & 78.9 & 75.5 & \textbf{77.8} & 75.6$\pm$0.2 & $+2.2$ \\
\bottomrule
\end{tabular*}
\caption{Qwen3.5 four-task mean score (0--100) under symmetric W4/G128 fake quantization of visual linear weights under the unified 200K-pixel quantization protocol (BF16 matches Table~\ref{tab:quant_packed_full} exactly). VVN and Random use equal BF16 scalar budgets (+Random reports 3-seed mean $\pm$ sample SD; Gap is +VVN minus +Random from unrounded scores); bold marks the best W4 variant.}
\label{tab:quant_fake}
\end{supplementtable}

Table~\ref{tab:quant_packed_vit} reports affine UINT4/G128 packing of visual attention and MLP weights while the language decoder remains BF16 under the exact same unified 200K-pixel protocol.
Under this deployable visual-only packed setting, VVN protection significantly exceeds 3-seed matched-random protection at both scales: $+2.0\pp$ on 0.8B ($56.6$ vs. $54.6\pm 0.1$, 95\% CI $[+0.99, +3.00]$) and $+1.2\pp$ on 9B ($78.1$ vs. $76.9\pm 0.1$, $[+0.40, +1.97]$).
Thus, all six Qwen3.5 model--quantizer combinations under the unified 200K-pixel protocol show statistically significant gains over both unprotected W4 and 3-seed matched-random protection.

\begin{supplementtable}
\centering
\fontsize{9}{11}\selectfont
\setlength{\tabcolsep}{2.5pt}
\begin{tabular*}{\columnwidth}{@{\extracolsep{\fill}}cccccc@{}}
\toprule
Model & BF16 & W4 & +VVN & +Random (3-seed) & Gap \\
\midrule
0.8B & 60.6 & 54.9 & \textbf{56.6} & 54.6$\pm$0.1 & $+2.0$ \\
9B   & 78.9 & 76.8 & \textbf{78.1} & 76.9$\pm$0.1 & $+1.2$ \\
\bottomrule
\end{tabular*}
\caption{Qwen3.5 with affine UINT4/G128 packed visual weights under the unified 200K-pixel quantization protocol (BF16 matches Table~\ref{tab:quant_packed_full} exactly); values are four-task mean scores (0--100), +Random reports 3-seed mean $\pm$ sample SD, Gap is +VVN minus +Random from unrounded scores, and bold marks the best W4 variant.}
\label{tab:quant_packed_vit}
\end{supplementtable}

\paragraph{Cross-backbone transfer.}
Table~\ref{tab:quant_llava} extends VVN-aware protection to LLaVA-1.5-7B under the unified main-table four-task mean (BF16 mean $30.8$) with 3-seed matched-random controls.
Because unprotected W4 drops less than $1\pp$ on LLaVA-1.5-7B ($30.8\to 29.8$--$30.6$), gains are correspondingly modest: visual-only packed W4 gives $+0.5\pp$ over unprotected W4 ($[+0.11, +0.98]$) and $+0.3\pp$ over 3-seed matched-random ($[-0.08, +0.79]$), while visual fake and ViT+LLM packed settings remain within noise of matched-random protection.
All settings are weight-only: activations, KV cache, projector, embeddings, and the language-model head remain BF16.

\begin{supplementtable}
\centering
\fontsize{9}{11}\selectfont
\setlength{\tabcolsep}{1.8pt}
\begin{tabular*}{\columnwidth}{@{\extracolsep{\fill}}ccccc@{}}
\toprule
Setting & W4 & +VVN & +Rand. (3-seed) & Gap [95\% CI] \\
\midrule
Vis. fake & 30.6 & \textbf{30.6} & 30.5$\pm$0.2 & $+0.1\,[-0.32,\,0.43]$ \\
Vis. packed & 29.8 & \textbf{30.3} & 30.0$\pm$0.2 & $+0.3\,[-0.08,\,0.79]$ \\
Vis.+LLM & \textbf{30.1} & 30.0 & 30.1$\pm$0.3 & $-0.1\,[-0.51,\,0.32]$ \\
\bottomrule
\end{tabular*}
\caption{LLaVA-1.5-7B cross-backbone check under the unified main-table protocol (BF16 four-task mean: 30.8). Values are four-task means (\%); +Rand. reports 3-seed mean $\pm$ sample SD (seeds $\{0,1,2\}$), and Gap [95\% CI] compares +VVN against the 3-seed random mean via paired bootstrap (20,000 resamples, seed 42; computed from unrounded scores).}
\label{tab:quant_llava}
\end{supplementtable}

Every quantization comparison is made within one table because fake, visual-only packed, and ViT+LLM packed settings use different quantizers or scopes.

\section{Complete Cross-Family Evidence for Visual Aphasia}

Table~\ref{tab:app_main_other} reports the eight non-Qwen configurations across diverse vision towers and language backbones, while Table~\ref{tab:app_main_qwen} expands the Qwen evidence across scales and model generations.
Together, the two tables cover all 13 evaluated model configurations and all seven benchmarks under the activation-off protocol.
The first four benchmarks require direct use of image evidence, while VQAv2, GQA, and MMBench provide broader vision-language checks under the same intervention protocol.
Within each dataset, Base, Random-off, Vital-off, and Blank share the same images, prompts, decoding settings, and strict official evaluation script.
For the three general benchmarks, within-model contrasts give the clearest view because strict answer extraction interacts with each model's response style.

\begin{table*}[t]
\centering
\scriptsize
\setlength{\tabcolsep}{3.0pt}
\resizebox{\textwidth}{!}{%
\begin{tabular}{llccccccccc}
\toprule
\multirow{2}{*}{Model} & \multirow{2}{*}{Setting} & \multicolumn{5}{c}{Image-dependent benchmarks} & \multicolumn{4}{c}{General VL benchmarks} \\
\cmidrule(lr){3-7}\cmidrule(lr){8-11}
& & TextVQA & OCRBench & DocVQA & ChartQA & Img. mean & VQAv2 & GQA & MMBench & Gen. mean \\
\midrule
\multirow{4}{*}{Qwen3.5-9B} & Base & 85.0 & 88.6 & 94.1 & 76.6 & 86.1 & 79.5 & 67.0 & 85.8 & 77.4 \\
 & Random-off & 85.0 & 85.6 & 93.7 & 76.8 & 85.3 & 78.8 & 67.0 & 84.8 & 76.9 \\
 & Vital-off & 6.0 & 1.4 & 9.2 & 18.2 & 8.7 & 39.6 & 35.2 & 25.0 & 33.3 \\
 & Blank & 5.7 & 0.6 & 9.2 & 18.2 & 8.4 & 37.7 & 34.6 & 21.6 & 31.3 \\
\midrule
\multirow{4}{*}{Qwen3.5-2B} & Base & 77.7 & 83.8 & 88.5 & 65.2 & 78.8 & 77.5 & 63.8 & 76.0 & 72.4 \\
 & Random-off & 77.8 & 82.0 & 88.2 & 65.4 & 78.3 & 77.2 & 62.6 & 76.0 & 71.9 \\
 & Vital-off & 7.3 & 0.6 & 6.9 & 17.2 & 8.0 & 39.4 & 33.0 & 16.2 & 29.5 \\
 & Blank & 8.9 & 1.4 & 6.9 & 16.6 & 8.4 & 37.2 & 31.8 & 15.8 & 28.3 \\
\midrule
\multirow{4}{*}{Qwen3.5-0.8B} & Base & 67.8 & 77.2 & 84.4 & 57.2 & 71.6 & 71.4 & 58.0 & 65.8 & 65.1 \\
 & Random-off & 67.0 & 77.0 & 84.2 & 58.6 & 71.7 & 71.8 & 56.2 & 66.2 & 64.7 \\
 & Vital-off & 6.8 & 0.2 & 5.6 & 17.6 & 7.6 & 33.5 & 32.4 & 11.2 & 25.7 \\
 & Blank & 4.1 & 0.4 & 6.0 & 15.4 & 6.5 & 35.2 & 33.2 & 14.8 & 27.7 \\
\midrule
\multirow{4}{*}{Qwen3-VL-8B} & Base & 71.7 & 85.2 & 91.8 & 75.0 & 80.9 & 80.8 & 67.8 & 87.0 & 78.5 \\
 & Random-off & 72.7 & 85.0 & 91.7 & 75.0 & 81.1 & 81.0 & 67.2 & 86.8 & 78.3 \\
 & Vital-off & 2.9 & 0.2 & 6.5 & 16.0 & 6.4 & 40.1 & 33.2 & 22.4 & 31.9 \\
 & Blank & 2.5 & 0.2 & 6.8 & 16.0 & 6.4 & 35.5 & 31.4 & 22.2 & 29.7 \\
\midrule
\multirow{4}{*}{Qwen2.5-VL-7B} & Base & 79.7 & 86.0 & 91.1 & 74.4 & 82.8 & 64.1 & 48.6 & 85.0 & 65.9 \\
 & Random-off & 80.1 & 84.4 & 90.1 & 74.6 & 82.3 & 62.6 & 49.0 & 83.6 & 65.1 \\
 & Vital-off & 2.8 & 1.2 & 5.3 & 9.4 & 4.7 & 8.4 & 6.8 & 22.8 & 12.7 \\
 & Blank & 4.5 & 1.0 & 6.8 & 9.4 & 5.4 & 12.8 & 14.0 & 25.6 & 17.5 \\
\bottomrule
\end{tabular}
}
\caption{Complete Qwen-family activation-off scores (0--100) with descriptive means. Img. mean averages the four image-dependent tasks; Gen. mean averages the three general VL benchmarks.}
\label{tab:app_main_qwen}
\end{table*}

For every Qwen-family model in Table~\ref{tab:app_main_qwen}, Vital-off approaches Blank on the four image-dependent benchmarks, whereas Random-off remains near Base.

\begin{table*}[t]
\centering
\scriptsize
\setlength{\tabcolsep}{2.8pt}
\resizebox{\textwidth}{!}{%
\begin{tabular}{llccccccccc}
\toprule
\multirow{2}{*}{Model} & \multirow{2}{*}{Setting} & \multicolumn{5}{c}{Image-dependent benchmarks} & \multicolumn{4}{c}{General VL benchmarks} \\
\cmidrule(lr){3-7}\cmidrule(lr){8-11}
& & TextVQA & OCRBench & DocVQA & ChartQA & Img. mean & VQAv2 & GQA & MMBench & Gen. mean \\
\midrule
\multirow{4}{*}{LLaVA-1.5-7B} & Base & 48.9 & 28.2 & 21.3 & 24.8 & 30.8 & 73.0 & 67.8 & 60.2 & 67.0 \\
 & Random-off & 48.8 & 28.6 & 21.1 & 24.2 & 30.7 & 72.9 & 67.0 & 60.0 & 66.6 \\
 & Vital-off & 6.9 & 1.8 & 1.9 & 3.6 & 3.6 & 35.8 & 38.2 & 12.6 & 28.9 \\
 & Blank & 3.0 & 2.0 & 5.1 & 15.4 & 6.4 & 35.7 & 35.4 & 15.2 & 28.8 \\
\midrule
\multirow{4}{*}{LLaVA-OV-8B} & Base & 78.1 & 74.0 & 81.8 & 72.2 & 76.5 & 78.0 & 62.6 & 83.2 & 74.6 \\
 & Random-off & 78.1 & 74.6 & 83.0 & 72.4 & 77.0 & 77.8 & 63.2 & 83.8 & 74.9 \\
 & Vital-off & 7.6 & 2.2 & 7.6 & 17.0 & 8.6 & 43.6 & 36.8 & 32.6 & 37.7 \\
 & Blank & 7.3 & 2.6 & 8.7 & 19.4 & 9.5 & 38.5 & 32.4 & 23.6 & 31.5 \\
\midrule
\multirow{4}{*}{MiniCPM-V-4.6} & Base & 69.9 & 79.8 & 83.0 & 61.2 & 73.5 & 67.2 & 52.0 & 76.0 & 65.1 \\
 & Random-off & 69.8 & 79.2 & 83.2 & 63.2 & 73.9 & 65.0 & 52.4 & 75.2 & 64.2 \\
 & Vital-off & 2.8 & 0.0 & 4.1 & 12.4 & 4.8 & 21.2 & 21.4 & 20.0 & 20.9 \\
 & Blank & 1.3 & 0.2 & 3.2 & 9.0 & 3.4 & 21.2 & 17.8 & 17.0 & 18.7 \\
\midrule
\multirow{4}{*}{MiniCPM-V-4.6 Thinking} & Base & 69.4 & 79.6 & 82.2 & 58.4 & 72.4 & 66.6 & 50.0 & 76.6 & 64.4 \\
 & Random-off & 69.1 & 78.2 & 81.2 & 60.6 & 72.3 & 66.4 & 48.2 & 75.8 & 63.5 \\
 & Vital-off & 2.0 & 0.0 & 2.2 & 6.0 & 2.6 & 21.7 & 17.4 & 16.2 & 18.4 \\
 & Blank & 0.8 & 0.0 & 1.4 & 3.2 & 1.3 & 8.3 & 10.2 & 16.6 & 11.7 \\
\midrule
\multirow{4}{*}{InternVL3.5-1B} & Base & 50.8 & 75.2 & 47.1 & 57.8 & 57.7 & 63.8 & 35.0 & 71.4 & 56.7 \\
 & Random-off & 52.0 & 72.4 & 46.4 & 57.6 & 57.1 & 63.4 & 35.6 & 70.2 & 56.4 \\
 & Vital-off & 17.7 & 7.6 & 12.6 & 24.4 & 15.6 & 43.8 & 29.2 & 42.8 & 38.6 \\
 & Blank & 4.8 & 0.2 & 7.0 & 12.4 & 6.1 & 31.8 & 23.6 & 17.8 & 24.4 \\
\midrule
\multirow{4}{*}{InternVL3.5-8B} & Base & 62.2 & 79.2 & 58.9 & 71.2 & 67.9 & 74.1 & 64.6 & 82.6 & 73.8 \\
 & Random-off & 62.7 & 79.0 & 58.1 & 69.4 & 67.3 & 74.2 & 65.2 & 81.6 & 73.7 \\
 & Vital-off & 33.2 & 34.4 & 21.1 & 52.6 & 35.3 & 61.9 & 55.2 & 65.0 & 60.7 \\
 & Blank & 6.0 & 1.2 & 8.8 & 18.4 & 8.6 & 37.4 & 35.0 & 22.4 & 31.6 \\
\midrule
\multirow{4}{*}{GLM-4.6V-Flash} & Base & 84.4 & 89.6 & 90.9 & 65.8 & 82.7 & 78.8 & 66.4 & 83.0 & 76.1 \\
 & Random-off & 84.0 & 89.4 & 89.7 & 65.2 & 82.1 & 78.6 & 66.6 & 82.6 & 75.9 \\
 & Vital-off & 28.9 & 47.0 & 50.2 & 48.2 & 43.6 & 60.2 & 50.2 & 62.6 & 57.7 \\
 & Blank & 7.4 & 1.6 & 9.4 & 18.6 & 9.2 & 38.0 & 36.4 & 23.8 & 32.7 \\
\midrule
\multirow{4}{*}{DeepSeek-VL-7B} & Base & 59.6 & 66.4 & 39.9 & 48.8 & 53.7 & 71.8 & 53.8 & 51.8 & 59.1 \\
 & Random-off & 58.6 & 63.2 & 38.5 & 49.0 & 52.3 & 70.2 & 53.2 & 51.4 & 58.3 \\
 & Vital-off & 27.8 & 23.6 & 13.0 & 21.4 & 21.4 & 39.6 & 29.4 & 22.4 & 30.5 \\
 & Blank & 7.0 & 0.6 & 7.8 & 12.4 & 7.0 & 34.8 & 24.2 & 11.2 & 23.4 \\
\bottomrule
\end{tabular}
}
\caption{Complete non-Qwen activation-off scores (0--100) with descriptive means. The within-model Random-off--Vital-off gap isolates the effect of targeted neuron selection across architectures.}
\label{tab:app_main_other}
\end{table*}

Table~\ref{tab:app_main_other} extends the targeted intervention effect across distinct vision towers and language backbones.
For every reported model, Random-off remains substantially above Vital-off on the image-dependent mean, showing that the effect follows neuron identity across architectures.

\section{Concentration, Calibration, and Selection Efficiency}

The alpha sweep, rescaling curve, and unified 500-question high-norm sweep test three complementary properties: concentration, calibration, and selection efficiency.
Table~\ref{tab:app_alpha500} gives the exact TextVQA-500 values behind Figure~\ref{fig:alpha}.
At $\alpha=0.0005$, Qwen3.5-2B ($k=110$) and 9B ($k=110$) already enter the blank-image range, and Qwen3.5-0.8B reaches the same regime at $\alpha=0.001$ ($k=64$).
The main activation-off table uses separately selected sets with $\alpha=0.002$ for Qwen3.5-0.8B/9B and $\alpha=0.004$ for Qwen3.5-2B; because $\alpha$ is a site-local pre-intersection fraction, it defines selection inside each experiment rather than a universal final neuron count.

\begin{table*}[t]
\centering
\scriptsize
\setlength{\tabcolsep}{3.0pt}
\begin{tabular}{lcccccccccc}
\toprule
Model & Base & Blank & $5\!\times\!10^{-5}$ & $10^{-4}$ & $2\!\times\!10^{-4}$ & $5\!\times\!10^{-4}$ & $0.001$ & $0.002$ & $0.004$ & Random-off \\
\midrule
Qwen3.5-0.8B & 67.8 & 4.1 & 25.0 & 13.7 & 14.6 & 10.0 & 6.0 & 6.7 & 5.0 & 66.8$\pm$0.6 @ 0.002 \\
Qwen3.5-2B & 77.7 & 8.9 & 9.6 & 9.6 & 9.6 & 8.6 & 7.9 & 7.3 & 7.1 & 78.2$\pm$0.5 @ 0.0005 \\
Qwen3.5-9B & 85.0 & 5.7 & 55.1 & 55.1 & 55.1 & 5.2 & 4.4 & 5.3 & 4.4 & 84.4$\pm$0.2 @ 0.0005 \\
\bottomrule
\end{tabular}
\caption{TextVQA-500 accuracies (\%) underlying Figure~\ref{fig:alpha}. Qwen3.5-2B and 9B enter the blank-image range at $\alpha=0.0005$ ($k=110$), and 0.8B at $\alpha=0.001$ ($k=64$), while matched 3-seed Random-off stays near Base (reported at $\alpha=0.002$ for 0.8B and $\alpha=0.0005$ for 2B/9B).}
\label{tab:app_alpha500}
\end{table*}

Table~\ref{tab:app_scaling} gives the exact values behind Figure~\ref{fig:rescaling}, fixing $\alpha=0.0005$ ($110$ visual neurons per model) and treating $r=1$ as the pretrained activation scale (matching Table~\ref{tab:main_qwen35} Base identically).
Both Vital-scaled curves peak at $r=1.0$ and collapse under strong attenuation or amplification, whereas Random-scaled curves stay flat across the full range.

\begin{table*}[t]
\centering
\small
\setlength{\tabcolsep}{4.0pt}
\begin{tabular}{llcccccccccc}
\toprule
Model & Condition & $r=0$ & $0.25$ & $0.5$ & $0.75$ & $1.0$ & $1.25$ & $1.5$ & $1.75$ & $2.0$ & $4.0$ \\
\midrule
Qwen3.5-2B & Vital-scaled & 8.6 & 32.9 & 62.8 & 77.1 & 77.7 & 77.2 & 69.4 & 56.9 & 18.4 & 7.2 \\
Qwen3.5-2B & Random-scaled & 78.6 & 78.4 & 77.4 & 78.7 & 77.7 & 78.4 & 78.7 & 78.1 & 78.7 & 78.0 \\
Qwen3.5-9B & Vital-scaled & 5.3 & 55.0 & 75.4 & 84.5 & 85.0 & 81.6 & 67.6 & 40.7 & 17.8 & 5.6 \\
Qwen3.5-9B & Random-scaled & 84.7 & 84.7 & 85.3 & 85.0 & 85.0 & 84.7 & 84.9 & 84.8 & 84.7 & 84.9 \\
\bottomrule
\end{tabular}
\caption{TextVQA-500 accuracies (\%) for Figure~\ref{fig:rescaling}. Vital-scaled performance peaks at the pretrained scale ($r=1.0$) and returns to the blank-like range in either direction, while Random-scaled stays near Base; $r=0$ matches activation-off (within $0.1\pp$ batched-inference variance vs.\ Table~\ref{tab:app_alpha500}).}
\label{tab:app_scaling}
\end{table*}

Table~\ref{tab:app_highnorm_full} reports the unified TextVQA-500 sweep comparing VVN and weight $L_2$-norm selection on the exact same 500 questions and site-matched neuron counts $k$ across all three Qwen3.5 scales.
Across all three sizes, parameter-norm ranking requires $2.7\times$--$5.0\times$ more neurons to reach $\le 7\%$ accuracy (matching VVN's blank-like floor).

\begin{table*}[t]
\centering
\scriptsize
\setlength{\tabcolsep}{4.2pt}
\begin{tabular}{lccccccccc}
\toprule
\multirow{2}{*}{$\alpha$ (pre-int.)} & \multicolumn{3}{c}{Qwen3.5-0.8B (Base 67.8)} & \multicolumn{3}{c}{Qwen3.5-2B (Base 77.7)} & \multicolumn{3}{c}{Qwen3.5-9B (Base 85.0)} \\
\cmidrule(lr){2-4}\cmidrule(lr){5-7}\cmidrule(lr){8-10}
 & $k$ & VVN & High-norm & $k$ & VVN & High-norm & $k$ & VVN & High-norm \\
\midrule
$5\!\times\!10^{-5}$ & 4 & 25.0 & 67.4 & 97 & 9.6 & 28.4 & 14 & 55.1 & 50.2 \\
0.0001 & 8 & 13.7 & 66.9 & 97 & 9.6 & 28.4 & 27 & 55.1 & 48.0 \\
0.0002 & 17 & 14.6 & 65.7 & 97 & 9.6 & 28.4 & 54 & 55.1 & 48.7 \\
0.0005 & 41 & 10.0 & 62.2 & 110 & 8.6 & 30.9 & 110 & 5.2 & 26.4 \\
0.001 & 64 & 6.0 & 56.6 & 136 & 7.9 & 27.4 & 137 & 4.4 & 28.1 \\
0.002 & 126 & 6.7 & 8.8 & 261 & 7.3 & 10.6 & 295 & 5.3 & 6.0 \\
0.004 & 191 & 5.0 & 5.9 & 547 & 7.1 & 6.9 & 696 & 4.4 & 6.1 \\
\bottomrule
\end{tabular}
\caption{Unified TextVQA-500 comparison of VVN vs. weight $L_2$-norm ablation at exact site-matched neuron counts $k$ across Qwen3.5-0.8B, 2B, and 9B.}
\label{tab:app_highnorm_full}
\end{table*}

\section{Additional Mechanistic, Control, and Deployment Analyses}

To further characterize the boundaries and practical implications of VVNs, Tables~\ref{tab:app_rebuttal_controls}--\ref{tab:app_vvn_sites} report additional ranking, granularity, magnitude, probe-rule, standalone-ViT, quantization-prior, multi-seed, deployment, and site-distribution analyses.

\begin{table*}[t]
\centering
\scriptsize
\setlength{\tabcolsep}{4.0pt}
\begin{tabular}{@{}lll@{}}
\toprule
Control group & Setting / Comparison & Measured result \\
\midrule
\multirow{2}{*}{(a) Ranking controls (9B, $k=110$)}
 & TextVQA-500 accuracy (VVN / Ablation / Norm / Act$\times$Grad / Grad) & \textbf{5.2} / 14.5 / 26.4 / 32.6 / 83.0\% \\
 & Overlap with VVN (neurons: Norm / Act$\times$Grad / Grad / Abl.); VVN vs. AG time & 10 / 44 / 5 / 6; 2.11 s vs. 7.99 s \\
\midrule
\multirow{2}{*}{(b) Granularity controls (9B)}
 & Head budget ($k=72$): Neuron-level VVN vs. single attention head & \textbf{47.0\%} vs. 84.5\% \\
 & Layer budget ($k=10{,}064$): Neuron-level VVN vs. full vision layer & \textbf{5.2\%} vs. 67.1\% \\
\midrule
\multirow{2}{*}{(c) Magnitude \& energy (9B)}
 & Full zeroing ($k=110$, non-VVN): VVN vs. HighAct / NearRMS & \textbf{5.2\%} vs. 13.3\% / 21.0\% \\
 & Equal-energy partial attenuation (200 Q): VVN vs. Other neurons & 77.6\% vs. 17.8\% (magnitude contributes) \\
\midrule
\multirow{3}{*}{(d) Specificity \& overlap}
 & Image-swap answer-change \% (Base $\to$ Vital-off): 0.8B / 9B & 98\% $\to$ 17\% (0.8B); 96\% $\to$ 57\% (9B) \\
 & Text-only MMLU (9B, 114 Q): Base vs. Vital-off & 75.4\% vs. 75.4\% (114/114 identical) \\
 & Independent TextVQA (268) vs. GQA (259) at $\alpha=0.002$ & 192 shared (Jaccard 0.573, Overlap 0.741) \\
\midrule
\multirow{2}{*}{(e) Selection rule (3 probe pairs)}
 & Global 1-img top-$\alpha$ / Global 1-img top-$k$: TextVQA / GQA mean & 38.6 / 45.8\% (top-$\alpha$); 45.0 / 46.6\% (top-$k$) \\
 & Two-image site intersection: TextVQA / GQA mean (min--max range) & \textbf{12.0 / 30.1\%} (5.9--23.9 / 25.2--38.8\%) \\
\midrule
\multirow{2}{*}{(f) Standalone ViTs (CIFAR-100)}
 & CLIP ViT-L/14 (Base / VVN / Random / Blank) & 76.3 / \textbf{1.1} / 76.6 / 1.0\% \\
 & DINOv2-Small (Base / VVN / Random / Blank) & 78.3 / \textbf{2.0} / 79.2 / 1.0\% \\
\bottomrule
\end{tabular}
\caption{Summary of additional mechanistic controls. (a) Ranking controls on Qwen3.5-9B TextVQA-500 (110 site-matched neurons; Base 85.0, Blank 5.7) and calibration cost on shared inputs. (b) Coarse head/layer controls at equal neuron budgets. (c) Non-VVN magnitude/energy controls on Qwen3.5-9B. (d) Image-swap answer-change rate (100 questions), text-only MMLU-114 accuracy (57 subjects), and independent TextVQA vs. GQA overlap ($\alpha=0.002$). (e) Single-image global vs. two-image site-intersection selection (3 probe pairs, TextVQA/GQA-500 means). (f) Standalone ViT classification on CIFAR-100 (1,000 images).}
\label{tab:app_rebuttal_controls}
\end{table*}

\begin{table*}[t]
\centering
\scriptsize
\setlength{\tabcolsep}{3.6pt}
\begin{tabular}{@{}lccccccc@{}}
\toprule
\multicolumn{8}{c}{(a) Same-budget quantization priors on Qwen3.5-0.8B TextVQA-500 (\%)} \\
\midrule
Protocol & W4 & +Rand. (3-seed) & +HighNorm & +QuantErr & +Hdiag / +GPTQ & +Act$\times$Grad & +VVN \\
\midrule
Unified 200K-px (Table~\ref{tab:quant_packed_full}) & 49.8 & 50.1$\pm$0.3 & 49.7 & 49.3 & --- & \textbf{52.5} & 51.9 \\
200K-px reference (incl.\ GPTQ) & 49.2 & 48.7$\pm$0.1 & 49.0 & 48.9 & 49.2 / 51.6 & \textbf{51.8} & \textbf{51.8} \\
\midrule
\multicolumn{8}{c}{(b) Single-card 32 GB deployment throughput for Qwen3.5-9B (two BF16 copies exceed single-card capacity)} \\
\midrule
Configuration & Replicas & Peak mem./copy & Wall time (16 req.) & Mean lat. (s) & Throughput (tok/s) & vs. BF16$\times$1 & Note \\
\midrule
BF16$\times$1 & 1 & 19.00 GB & 83.3 s & 5.20 & 12.30 & $1.00\times$ & Cannot fit $\times 2$ \\
VVN-W4$\times$1 & 1 & 8.39 GB & 96.7 s & 6.02 & 10.59 & $0.86\times$ & Saves 10.6 GB \\
VVN-W4$\times$2 & 2 & 2$\times$8.37 GB & 50.8 s & 6.30 & \textbf{20.14} & \textbf{1.64$\times$} & +63.8\% tok/s \\
\bottomrule
\end{tabular}
\caption{Informed quantization priors and dual-instance deployment throughput. (a) Qwen3.5-0.8B TextVQA-500 ViT+LLM affine W4/G128 with equal 0.166\% visual BF16 scalar budgets (+Rand. reports 3-seed mean $\pm$ sample SD; bold marks the highest score per row). (b) Single-card 32 GB Ascend 910B deployment throughput for Qwen3.5-9B (batch 1/replica, 64 output tokens, 16 CPU cores/card; memory reported in decimal GB).}
\label{tab:app_quant_priors_deploy}
\end{table*}

\begin{table*}[t]
\centering
\scriptsize
\setlength{\tabcolsep}{2.6pt}
\resizebox{\textwidth}{!}{%
\begin{tabular}{lccccccccc}
\toprule
Model & TextVQA & OCRBench & DocVQA & ChartQA & Img. mean & VQAv2 & GQA & MMBench & Gen. mean \\
\midrule
Qwen3.5-9B & 84.8$\pm$0.7 & 87.2$\pm$1.4 & 93.9$\pm$0.2 & 76.9$\pm$0.1 & 85.7$\pm$0.4 & 79.0$\pm$0.4 & 66.9$\pm$0.1 & 85.7$\pm$0.8 & 77.2$\pm$0.3 \\
Qwen3.5-2B & 78.4$\pm$0.6 & 82.1$\pm$0.1 & 88.7$\pm$0.4 & 64.9$\pm$0.5 & 78.5$\pm$0.2 & 78.0$\pm$0.9 & 62.8$\pm$0.2 & 76.0$\pm$0.0 & 72.3$\pm$0.4 \\
Qwen3.5-0.8B & 66.8$\pm$0.6 & 76.5$\pm$1.0 & 84.5$\pm$0.3 & 57.7$\pm$0.9 & 71.4$\pm$0.3 & 71.5$\pm$0.4 & 57.5$\pm$1.2 & 65.6$\pm$1.2 & 64.9$\pm$0.6 \\
Qwen3-VL-8B & 72.0$\pm$0.8 & 84.7$\pm$0.3 & 91.5$\pm$0.2 & 74.7$\pm$0.4 & 80.7$\pm$0.3 & 81.1$\pm$0.4 & 67.2$\pm$0.4 & 86.3$\pm$0.5 & 78.2$\pm$0.1 \\
Qwen2.5-VL-7B & 80.4$\pm$0.5 & 84.4$\pm$0.0 & 90.0$\pm$0.3 & 74.8$\pm$0.7 & 82.4$\pm$0.2 & 62.4$\pm$0.1 & 49.1$\pm$0.9 & 84.5$\pm$0.8 & 65.3$\pm$0.4 \\
LLaVA-OV-8B & 77.2$\pm$0.8 & 74.7$\pm$0.4 & 81.6$\pm$1.3 & 72.9$\pm$0.8 & 76.6$\pm$0.4 & 77.7$\pm$0.5 & 62.9$\pm$0.4 & 83.5$\pm$0.8 & 74.7$\pm$0.6 \\
LLaVA-1.5-7B & 48.2$\pm$0.6 & 28.5$\pm$0.8 & 21.3$\pm$0.8 & 24.6$\pm$0.4 & 30.6$\pm$0.5 & 72.6$\pm$0.6 & 67.3$\pm$0.2 & 60.4$\pm$0.7 & 66.7$\pm$0.1 \\
MiniCPM-V-4.6 & 69.4$\pm$0.4 & 78.7$\pm$0.5 & 82.9$\pm$0.5 & 62.1$\pm$1.1 & 73.2$\pm$0.5 & 66.2$\pm$1.0 & 51.9$\pm$0.5 & 75.7$\pm$0.4 & 64.6$\pm$0.4 \\
\bottomrule
\end{tabular}
}
\caption{Three-seed Random-off stability (seeds $\{0, 1, 2\}$; mean $\pm$ sample SD) across all eight main-table LVLMs and all seven benchmarks under the exact Table~\ref{tab:main_qwen35} protocol. Across independent random draws, Random-off stays tightly concentrated near Base with low variance ($\le 0.5\pp$ on Img. mean and $\le 0.6\pp$ on Gen. mean).}
\label{tab:app_3seed_random}
\end{table*}

\begin{table*}[t]
\centering
\scriptsize
\setlength{\tabcolsep}{4.0pt}
\begin{tabular}{lcccccccc}
\toprule
Model & Pre-int. $\alpha$ & Total $|S_{\mathrm{vital}}|$ & Attn Q & Attn K & Attn V & Attn Out & MLP FC1 / Hidden & MLP FC2 / Out \\
\midrule
Qwen3.5-9B (dose/rescale) & 0.0005 & 110 & 21 & 18 & 12 & 11 & 25 & 23 \\
Qwen3.5-9B (main) & 0.002 & 294 & 43 & 31 & 31 & 27 & 111 & 51 \\
Qwen3.5-2B (dose/rescale) & 0.0005 & 110 & 21 & 19 & 12 & 12 & 24 & 22 \\
Qwen3.5-2B (main) & 0.004 & 549 & 89 & 70 & 56 & 60 & 182 & 92 \\
Qwen3.5-0.8B (main) & 0.002 & 127 & 22 & 16 & 17 & 14 & 37 & 21 \\
Qwen3-VL-8B & 0.004 & 714 & 122 & 95 & 90 & 82 & 193 & 132 \\
Qwen2.5-VL-7B & 0.004 & 1103 & 131 & 130 & 86 & 74 & 595 & 87 \\
LLaVA-1.5-7B & 0.004 & 446 & 60 & 69 & 34 & 34 & 164 & 85 \\
LLaVA-OV-8B & 0.004 & 462 & 74 & 73 & 50 & 40 & 168 & 57 \\
MiniCPM-V-4.6 & 0.004 & 745 & 119 & 106 & 87 & 80 & 228 & 125 \\
MiniCPM-V-4.6 Thinking & 0.004 & 745 & 118 & 105 & 87 & 76 & 231 & 128 \\
InternVL3.5-1B & 0.010 & 1177 & 176 & 178 & 121 & 110 & 403 & 189 \\
InternVL3.5-8B & 0.010 & 959 & 163 & 150 & 103 & 82 & 290 & 171 \\
GLM-4.6V-Flash & 0.006 & 1065 & 180 & 155 & 130 & 127 & 306 & 167 \\
DeepSeek-VL-7B (high+low) & 0.006 & 1034 & 182 & 145 & 107 & 93 & 331 & 176 \\
\bottomrule
\end{tabular}
\caption{Per-site VVN neuron counts across evaluated model configurations. For Qwen3.5-9B ($\alpha=0.0005$, 110 neurons), VVNs span all 27/27 vision layers (2--7 neurons per layer). Gated-MLP and dual-tower variants sum corresponding sub-sites into MLP1/MLP2; minor count differences at equal $\alpha$ across experiments reflect independent two-probe intersections.}
\label{tab:app_vvn_sites}
\end{table*}

\clearpage
\onecolumn
\section{Seeing Visual Aphasia in Model Outputs}

The following examples move from final answers, to image-only generations, and finally to local patch-token readouts.
Together, these views show the same transition at three levels: language remains available, but the generated content stops following the real image.

\subsection{Standard TextVQA Answers}

Figure~\ref{fig:qual_textvqa} shows two Qwen3.5-2B TextVQA cases evaluated under the main-table protocol.
Base reads the relevant image text, whereas Vital-off remains fluent but gives image-inconsistent answers that resemble the blank-image condition.

\begin{supplementfigure}
\centering
\begin{minipage}[t]{0.48\linewidth}
\centering
\includegraphics[width=\linewidth,height=0.22\textheight,keepaspectratio]{figures/data_samples/textvqa_0000.jpg}
\vspace{1mm}
\scriptsize
\textbf{TextVQA camera}\\
\textbf{Question:} what is the brand of this camera?\\
\textbf{Base:} dakota\quad
\textbf{Vital-off:} nikon\quad
\textbf{Blank:} sony
\end{minipage}
\hfill
\begin{minipage}[t]{0.48\linewidth}
\centering
\includegraphics[width=\linewidth,height=0.22\textheight,keepaspectratio]{figures/data_samples/textvqa_0001.jpg}
\vspace{1mm}
\scriptsize
\textbf{TextVQA banner}\\
\textbf{Question:} what does the small white text spell?\\
\textbf{Base:} copenhagen\quad
\textbf{Vital-off:} answer\quad
\textbf{Blank:} none
\end{minipage}
\caption{Qwen3.5-2B TextVQA cases under the main-table protocol. Base reads the image text, whereas Vital-off gives fluent but image-inconsistent guesses resembling Blank.}
\label{fig:qual_textvqa}
\end{supplementfigure}

\subsection{The Model Can Still Follow Image-Irrelevant Instructions}

The arithmetic control keeps TextVQA images present but asks questions that do not depend on them.
Table~\ref{tab:text_control} of the main paper shows that all three evaluated Qwen-family models retain 98.4--99.2\% accuracy after Vital-off, and text-only MMLU-114 remains 75.4\% with 114/114 identical answers.
This control gives the key contrast for the qualitative examples: the intervention selectively disrupts image-conditioned content rather than the general ability to understand and answer.

\subsection{Image-Only Free Decoding}

These image-only probes remove task text and reveal what the visual stream alone evokes during free decoding.
They complement the standard TextVQA examples by isolating spontaneous visual content before a question guides answer extraction.

\begin{supplementfigure}
\centering
\begin{minipage}[t]{0.32\linewidth}
\centering
\includegraphics[width=\linewidth,height=0.16\textheight,keepaspectratio]{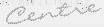}
\vspace{1mm}
\scriptsize
\textbf{OCRBench handwriting}\\
\textbf{Base:} centre.\\
\textbf{Vital-off:} A blank white square with no visible content or text.\\
\textbf{Blank:} An HTML table fragment.
\end{minipage}
\hfill
\begin{minipage}[t]{0.32\linewidth}
\centering
\includegraphics[width=\linewidth,height=0.16\textheight,keepaspectratio]{figures/data_samples/chartqa_0000.png}
\vspace{1mm}
\scriptsize
\textbf{ChartQA bar chart}\\
\textbf{Base:} A long-term price index bar chart for food commodities.\\
\textbf{Vital-off:} A black-and-white photograph of a person sitting on a chair.\\
\textbf{Blank:} An HTML paragraph with repeated digits.
\end{minipage}
\hfill
\begin{minipage}[t]{0.32\linewidth}
\centering
\includegraphics[width=\linewidth,height=0.16\textheight,keepaspectratio]{figures/data_samples/docvqa_0000.png}
\vspace{1mm}
\scriptsize
\textbf{DocVQA scanned chart}\\
\textbf{Base:} A line graph titled AGE ADJUSTED MOTOR VEHICLE ACCIDENT MORTALITY RATE CANADA.\\
\textbf{Vital-off:} A black-and-white photograph of a person's face in profile.\\
\textbf{Blank:} A completely black image with no visible elements.
\end{minipage}
\caption{Qwen3.5-2B image-only free decoding on OCRBench, ChartQA, and DocVQA images. Base outputs remain image-related, whereas Vital-off outputs drift toward unrelated or missing-content templates; Blank provides a no-image reference.}
\label{fig:app_qual_other}
\end{supplementfigure}

Figure~\ref{fig:app_qual_other} shows that, across OCR, chart, and document images, Base describes or reads the actual image, while Vital-off responses drift into unrelated scenes, missing-content reports, or repeated free-decoding templates.

\subsection{Patch-Token Readout}

The logit-lens visualization shows what image-token positions locally decode to for the same TextVQA camera image.
This view links the final answer changes to an earlier loss of image-related token content.

\begin{supplementfigure}
\centering
\setlength{\fboxsep}{2pt}
\begin{minipage}{0.96\linewidth}
\textbf{Base: image-conditioned readout}\\[-0.5mm]
\fbox{\includegraphics[width=0.985\linewidth]{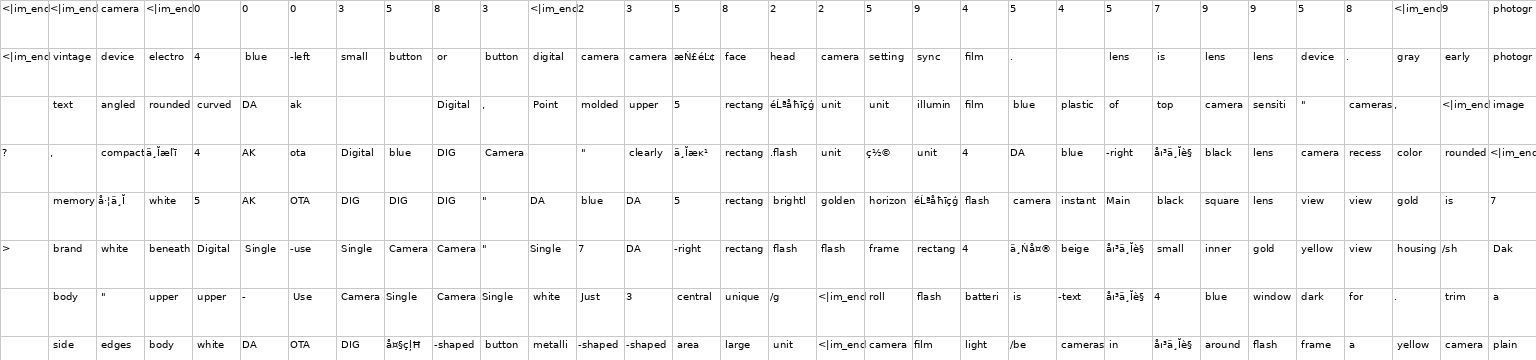}}
\end{minipage}

\vspace{3mm}
\hrule height 0.7pt
\vspace{3mm}

\begin{minipage}{0.96\linewidth}
\textbf{Blank: no-image reference}\\[-0.5mm]
\fbox{\includegraphics[width=0.985\linewidth]{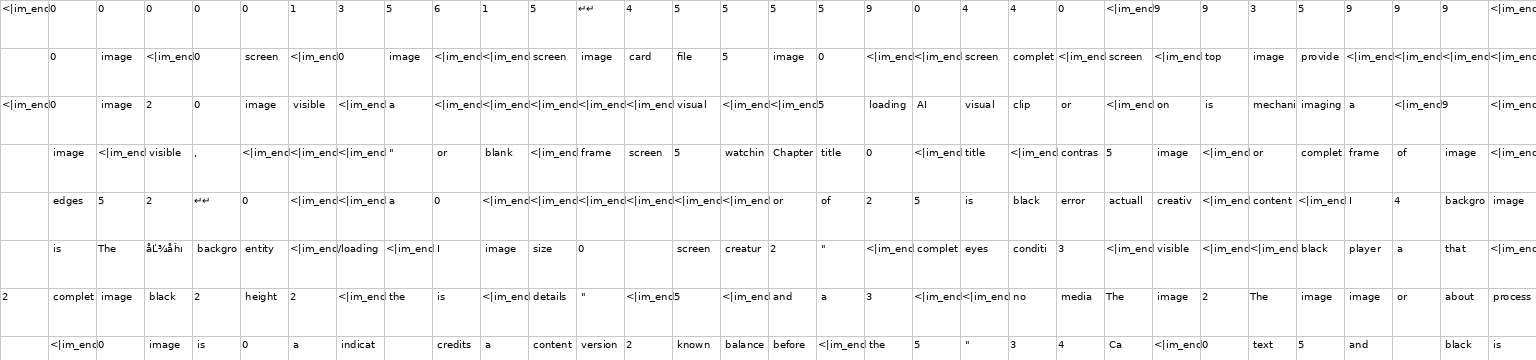}}
\end{minipage}

\vspace{3mm}
\hrule height 0.7pt
\vspace{3mm}

\begin{minipage}{0.96\linewidth}
\textbf{Vital-off: VVN-suppressed readout}\\[-0.5mm]
\fbox{\includegraphics[width=0.985\linewidth]{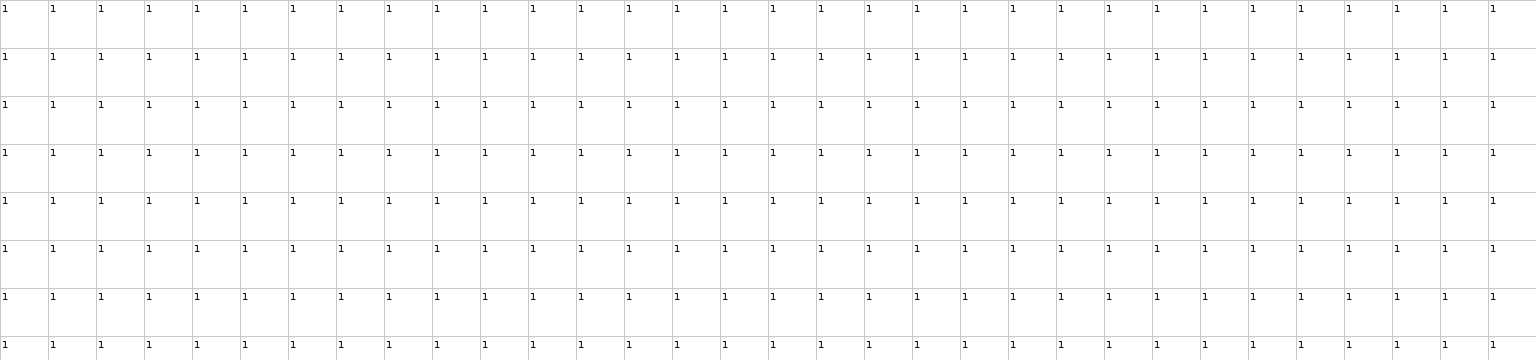}}
\end{minipage}
\caption{Patch-token logit-lens crops for the same TextVQA camera image. Borders, labels, and separators mark the three independent conditions. Base contains image-related terms, Blank provides a no-image reference, and Vital-off is dominated by repetitive, semantically disorganized tokens.}
\label{fig:app_logit_lens}
\end{supplementfigure}

In Figure~\ref{fig:app_logit_lens}, several Base patches decode to image-relevant words such as camera, digital, and lens; Blank is dominated by blank-image or generic image tokens; Vital-off becomes repetitive and semantically disorganized.
Together with the benchmark tables, these crops show that Vital-off disrupts local image-token content before final answer extraction.

\clearpage
\onecolumn
\begin{center}
\begin{minipage}{0.76\textwidth}
\section{Experimental Protocol and Reproducibility}

This section collects the shared settings used to produce the evidence above.
Within each dataset, Base, Random-off, Vital-off, and Blank use the same images, questions, decoding settings, metric, and strict official evaluation protocol.
All activation-off, fine-tuning, sensitivity, and cross-backbone tables (Tables~\ref{tab:main_qwen35}, \ref{tab:highnorm_compact}, \ref{tab:ft}, \ref{tab:bootstrap}, \ref{tab:quant_llava}, \ref{tab:app_main_qwen}, \ref{tab:app_main_other}, \ref{tab:app_alpha500}, \ref{tab:app_scaling}, \ref{tab:app_highnorm_full}, and \ref{tab:app_3seed_random}) share the exact Table~\ref{tab:main_qwen35} protocol.
All primary Qwen3.5 quantization tables (Tables~\ref{tab:quant_packed_full}, \ref{tab:quant_fake}, \ref{tab:quant_packed_vit}, and \ref{tab:app_quant_priors_deploy}(a)) share the exact same 500-question slices, prompts, thinking settings, token limits, decoding, and scoring as Table~\ref{tab:main_qwen35}, with image resolution uniformly capped at $200{,}704$ pixels (200K-px) across BF16, W4, +VVN, and 3-seed +Random to keep low-bit serving memory bounded; thus Table~\ref{tab:quant_packed_full}, Table~\ref{tab:quant_fake}, and Table~\ref{tab:quant_packed_vit} share identical BF16 baselines ($60.6$ for 0.8B and $78.9$ for 9B).
Quantization uses 500 examples from each of TextVQA, OCRBench, DocVQA, and ChartQA and reports their equally weighted mean with group size 128; VVN protection and Random protection differ only in which visual weights receive the shared BF16 residual budget.
The VVN budget sweep tests $\alpha$ from $5\!\times\!10^{-5}$ to $0.004$, selecting the smallest sparse regime that yields blank-like visual failure while matched Random-off stays near Base.
The activation-scale sweep tests $r\in\{0,0.25,0.5,0.75,1,1.25,1.5,1.75,2,4\}$.

\paragraph{Compute and software.}
All reproduction experiments, memory measurements, and multi-seed extensions were verified end-to-end on 8$\times$ Huawei Ascend 910B4 NPUs (32 GB HBM each, Python 3.11, PyTorch 2.8.0 + torch\_npu, Transformers 5.15.1, Safetensors), reproducing our original single-GPU NVIDIA RTX A6000 (48 GB, Python 3.11, PyTorch 2.11.0/CUDA 12.8, Transformers 5.10.2) findings.
Each main evaluation is deterministic (greedy decoding), Random-off and quantization random protection are verified across three random seeds ($\{0, 1, 2\}$, reporting mean $\pm$ sample SD with $\mathrm{ddof}=1$), the main paired bootstrap uses $B=20{,}000$ resamples (seed 20260628), and quantization bootstrap analyses use seed 42.

\paragraph{Code and artifact availability.}
All preprocessing, detection, intervention, evaluation, statistical analysis, fine-tuning, and quantization code, together with configuration files, neuron maps, and reproduction logs, are released under the MIT License at \url{https://github.com/cs-fisha/openVVNs}.
\end{minipage}
\end{center}

\end{document}